\documentclass[10pt,letterpaper]{article}
\usepackage[T1]{fontenc}
\usepackage{lmodern,microtype,amsmath,amssymb,booktabs,graphicx,xcolor,caption,array}
\usepackage[letterpaper,left=1.0in,right=1.0in,top=.82in,bottom=.82in]{geometry}
\usepackage[colorlinks=true,linkcolor=teal!50!black,citecolor=teal!55!black,urlcolor=blue!50!black]{hyperref}
\usepackage{fancyhdr,titlesec,enumitem,xurl,placeins,needspace}
\usepackage[numbers,sort&compress]{natbib}
\usepackage{listings}

\hypersetup{
  pdftitle={Minimalist Recursive Self-Improvement: Autonomous Strategy Evolution and Its Stability Limits},
  pdfauthor={Yuxiang Lu, Dongjie Wang, Dong Han},
  pdfsubject={Longitudinal mathematical self-improvement, autonomous strategy dynamics, and stability limits}
}

\titleformat{\section}{\large\bfseries}{\thesection}{.55em}{}\titlespacing*{\section}{0pt}{10pt}{3.5pt}
\titleformat{\subsection}{\normalsize\bfseries}{\thesubsection}{.5em}{}\titlespacing*{\subsection}{0pt}{7pt}{2.5pt}

\lstdefinestyle{tracebox}{
  basicstyle=\ttfamily\scriptsize,
  breaklines=true,
  breakatwhitespace=false,
  columns=fullflexible,
  keepspaces=true,
  frame=single,
  rulecolor=\color{black!22},
  backgroundcolor=\color{black!2},
  xleftmargin=4pt,
  xrightmargin=4pt,
  aboveskip=2.5pt,
  belowskip=3pt,
  showstringspaces=false
}

\newcommand{\fig}[3]{\begin{figure}[htbp]\centering\includegraphics[width=#2\linewidth]{figures/#1.pdf}\caption{#3}\end{figure}}
\newcommand{\pp}{\,pp}

\makeatletter
\newcommand{\appendixcontents}{%
  \section*{Appendix Contents}%
  \vspace{-2pt}%
  \begingroup
  \small
  \setlength{\parskip}{0pt}%
  \let\orig@l@section\l@section
  \renewcommand{\l@section}[2]{\vspace{-3pt}\orig@l@section{##1}{##2}}%
  \@starttoc{atc}%
  \endgroup
  \vspace{6pt}%
}
\newcommand{\appsec}[2]{%
  \section{#1}%
  \label{#2}%
  \addcontentsline{atc}{section}{\protect\numberline{\thesection}#1}%
}
\newcommand{\apppara}[1]{%
  \paragraph{#1.}%
  \phantomsection
  \addcontentsline{atc}{subsection}{#1}%
}
\newcommand{\appcase}[2]{%
  \subsection*{#1}%
  \phantomsection
  \addcontentsline{atc}{subsection}{#2}%
}
\makeatother

\begin{document}
\thispagestyle{plain}

\begin{center}
{\LARGE\bfseries Minimalist Recursive Self-Improvement:\par}
\vspace{3pt}
{\Large\bfseries Autonomous Strategy Evolution and Its Stability Limits\par}
\vspace{8pt}
{\normalsize
Yuxiang Lu,\; Dongjie Wang$^{*}$,\; Dong Han$^{*}$\par}
\vspace{4pt}
{\footnotesize
Northeast Normal University, Changchun, China\par}
\vspace{3pt}
{\footnotesize
\texttt{luyuxiang@nenu.edu.cn},\; \texttt{wangdongjie100@gmail.com},\; \texttt{handong@nenu.edu.cn}\\
$^{*}$Corresponding authors.\par}
\end{center}
\vspace{3pt}

\begin{quote}
\noindent\textbf{Abstract.}\;
Does sustained reasoning improvement require greater complexity in training design, training compute, and inference compute? We study \texttt{Qwen2.5-Math-1.5B} on a fixed, predominantly K12 mathematics corpus. Scaffolded supervised self-training (ScafRSI) improves over 22 generations but slows as entropy contracts sharply. Removing external scaffolds yields MinRSI, which learns directly from the base model via binary answer verification, rank-32 LoRA, and Dr.\ GRPO, without supervised warm-up, distillation, or learned reward models. Across three seeds, MinRSI matches ScafRSI's mean terminal accuracy in roughly one-tenth of its reported native accelerator-hours and surpasses it after 15 generations in under 30 A100-hours per text-only lineage. Uniform sampling sustains learning. Without length rewards, MinRSI more than doubles internal token efficiency. Under a shared 3,000-token inference budget, it outperforms long-reasoning baselines and rivals official Instruct performance, surpassing it on several benchmarks. Gains across 24 external mathematical views accompany generally modest non-mathematical degradation, with domain-specific losses. Programmatic reasoning emerges as a transient behavioral scaffold: Python code generation and simulated execution follow inverted-U trajectories across three dynamic Text seeds and Uniform, as do global and conditional execution benefits across three dynamic seeds, while accuracy rises. Forking matched R5 checkpoints into live Python training sustains tool invocation and improves tool-enabled accuracy at a cost to tool-free performance. Extending one online lineage to R17 reveals a mirrored failure mode: tool invocation rises while accuracy falls in both inference modes. These findings show that sustained self-improvement can accompany reductions in complexity and that strategy utilization is not a monotonic proxy for reasoning capability.
\end{quote}

\begin{center}
\vspace{-2pt}
{\small
\textbf{Code:}\; \url{https://github.com/TheKingOfFPS/MinRSI}\\
\textbf{Models:}\; \url{https://huggingface.co/YuxiangLu/MinRSI-1.5B}\par}
\end{center}
\vspace{2pt}

\section{Introduction}
\label{sec:intro}

Recent advances in mathematical reasoning with language models have largely proceeded by adding complexity along three fronts. Modern training pipelines combine cold-start supervised fine-tuning, distillation from frontier teachers, multi-candidate data filtering, learned reward models, and full-parameter optimization \cite{qwen2024math,deepseek2025r1,yu2025dapo}. Training budgets routinely scale to hundreds or thousands of accelerator-hours \cite{zeng2025simplerl,luo2025deepscalerblog,luo2025eecs}. At deployment time, many reasoning models rely on long chains of thought spanning thousands of tokens to unlock accuracy \cite{deepseek2025r1,qwen2025qwen3}. While each of these mechanisms can be effective, stacking them leaves a basic scientific question unresolved: \emph{must sustained capability growth rely on heavier training design, heavier training compute, and longer inference trajectories?}

Our investigation did not begin with minimalism. We first constructed a structured supervised self-improvement system, ScafRSI, that expands each generation through four competing candidate actions, dual-sample trajectory filtering, reference solutions, winner replay, and greedy checkpoint selection. Across three random seeds and twenty-two generations initialized from \texttt{Qwen2.5-Math-1.5B} Base, ScafRSI produces smooth, collapse-free improvement. Yet its marginal progress narrows substantially in the second half of training and finishes well below official instruction-tuned models. Auditing full-vocabulary token entropy reveals a sharp contraction. After a brief rise at generation~1, exact Shannon entropy falls from 0.424\,nats at initialization to a mean of 0.080\,nats at generation~22. This contrast between a heavily scaffolded, low-entropy supervised policy and the raw base model motivates a direct test of necessity.

\fig{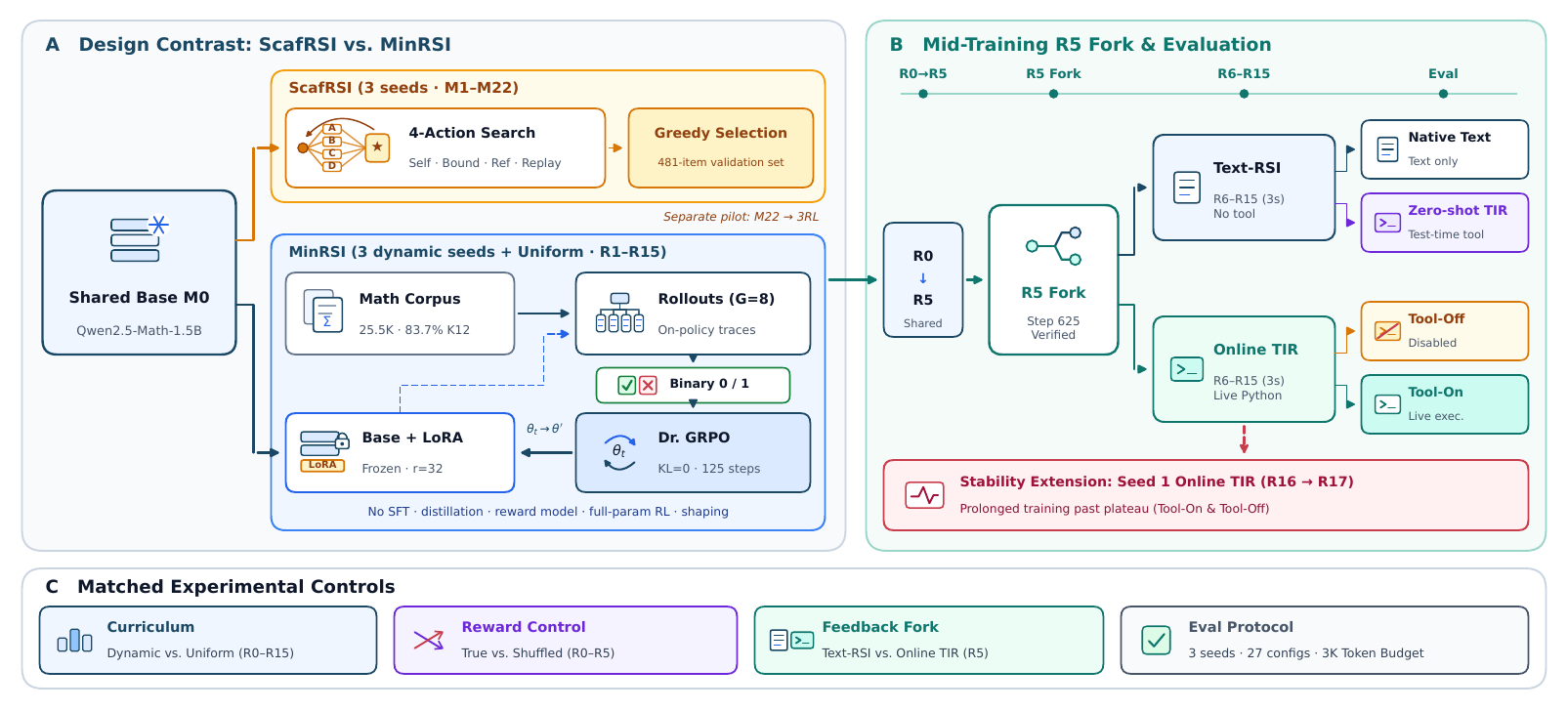}{1.00}{\label{fig:overview}\textbf{Overview of experimental systems, mid-training R5 fork, and matched controls.} \textbf{A}: Both systems initialize from \texttt{Qwen2.5-Math-1.5B} Base (M0). ScafRSI performs four-action supervised self-training across three seeds over M1--M22, alongside a separate M22-to-3RL pilot. MinRSI performs outcome-only reinforcement learning over R1--R15 using rank-32 LoRA, binary 0/1 verification, and Dr.\ GRPO without supervised warm-up, distillation, reward models, or shaping rewards. \textbf{B}: Shared R0--R5 checkpoints fork at step~625 into R6--R15 Text-RSI, evaluated in Native Text and Zero-shot TIR modes, and Online TIR, evaluated in Tool-Off and Tool-On modes; Seed~1 Online TIR extends to R17. \textbf{C}: Matched experimental controls cover curriculum sampling, within-group reward shuffling, environmental feedback, and unified evaluation under the 3,000-token inference budget.}

We strip away these external training scaffolds to build MinRSI, summarized in Figure~\ref{fig:overview}. Starting directly from \texttt{Qwen2.5-Math-1.5B} Base, MinRSI samples on-policy rollouts on a fixed predominantly K12 mathematics corpus, grades final answers with a strictly binary verifier, and updates a rank-32 LoRA adapter \cite{hu2022lora} via Dr.\ GRPO \cite{liu2025drgrpo} across fifteen continuous generations. There is no supervised warm-up, no external teacher or distillation, no learned reward model, no full-parameter tuning, and no explicit incentive for code generation, formatting, or conciseness. Removing these scaffolds does not destabilize long-horizon learning. Across three independent seeds, MinRSI reaches ScafRSI's terminal accuracy using roughly one-tenth of ScafRSI's reported native accelerator-hours, finishes over ten percentage points higher in under 30 A100-hours per text-only lineage, and transfers competitively to external benchmarks. Removing the adaptive curriculum in a uniform-sampling control preserves long-horizon growth. Without any brevity reward, MinRSI also shortens greedy solutions and reduces budget terminations, more than doubling token efficiency and outperforming heavily truncated long-chain-of-thought peers under a shared 3,000-token inference budget.

Removing human-prescribed solving templates also lets us observe how a policy organizes reasoning strategies on its own. In early text-only generations, despite having no Python interpreter, no dedicated coding dataset, and no code reward, the policy rapidly amplifies latent programmatic priors and generates Python code on nearly nine-tenths of development problems. Rather than locking in that behavior, all three dynamic seeds and the uniform control subsequently retreat from Python code generation by 19 to 29 percentage points while mathematical accuracy continues to climb. Across Python code generation rate and simulated execution rate on all four text lineages, and across global and conditional execution benefit on the three dynamic seeds, programmatic reasoning behaves as a temporary behavioral scaffold that expands and recedes autonomously.

To test how environmental feedback alters this trajectory, we forked verified generation-5 checkpoints during the rapid code-expansion phase into parallel text-only and live-Python training branches. Live execution sustains high tool invocation and raises Tool-On accuracy across three seeds, yet lowers standalone Tool-Off accuracy when the interpreter is disabled. Finally, pushing one online lineage past its plateau from generation~16 to generation~17 exposes the mirror image of the text-only retreat: tool invocation climbs to nearly 95\%, yet confirmed accuracy drops sharply in both Tool-On and Tool-Off evaluation.

This study makes three tightly linked contributions:
\begin{enumerate}[leftmargin=1.5em,itemsep=2.5pt,topsep=3pt]
\item \textbf{Contribution 1. Minimalist Self-Improvement across Three Dimensions of Complexity (Section~\ref{sec:c1}).} We test whether sustained self-improvement requires heavy training design complexity, training compute complexity, or inference compute complexity. Compared with the four-action ScafRSI baseline, outcome-only MinRSI sustains fifteen generations of learning directly from a raw 1.5B base model without supervised warm-up, teacher distillation, full-parameter updates, or strategy shaping, and retains viability under uniform sampling. Across three seeds, MinRSI reaches ScafRSI's mean terminal score in 7.8\%--9.5\% of ScafRSI's reported native accelerator-hours and surpasses it by 11.89\pp\ on ShadowAudit in under 30 A100-hours per text-only lineage. Under a shared 3,000-token inference budget, MinRSI shortens responses without length penalties, raises token efficiency $2.44\times$ in the representative lineage, and outperforms long-reasoning baselines including \texttt{DeepScaleR-1.5B-Preview} despite two orders of magnitude fewer reported training device-hours. These substantial mathematical gains are accompanied by generally modest degradation on the evaluated non-mathematical benchmarks rather than broad catastrophic forgetting, although domain-specific losses remain.
\item \textbf{Contribution 2. Autonomous Scaffolding Dynamics (Section~\ref{sec:c2}).} Under text-only outcome supervision, programmatic reasoning emerges as a transient behavioral scaffold rather than a monotonically reinforced habit. Four complementary measurements trace reproducible inverted-U trajectories while confirmed accuracy continues to rise: Python code generation rate and simulated execution rate across three dynamic seeds and a uniform control, alongside global execution benefit and conditional execution benefit across all three dynamic seeds. Fixed-item strategy paths across three observed checkpoints, together with a within-group reward-shuffling control, indicate that faithful correctness feedback drives this autonomous strategy reorganization.
\item \textbf{Contribution 3. Environmental Feedback and Stability Limits (Section~\ref{sec:c3}).} Forking verified generation-5 checkpoints mid-training into Text-RSI and Online TIR environments separates immediate test-time tool access from online training adaptation. A three-seed training-by-inference comparison across internal and external suites documents a replicated positive mode interaction alongside a standalone Tool-Off trade-off. Extending Seed~1 Online TIR to generation~17 reveals a mirrored degradation in which rising tool invocation accompanies falling accuracy and rebounding policy entropy.
\end{enumerate}

Five empirical observations unify these findings. Less external scaffolding can still support learning. Less training compute can reach comparable capability. Less strategy utilization can accompany better reasoning. Less inference compute can deliver more correct answers. Yet more training does not always yield more improvement. Across both environments, our evidence converges on one core scientific conclusion: \emph{strategy utilization is not a monotonic proxy for reasoning capability}.

\section{Experimental Systems, Controls, and Evaluation Protocol}
\label{sec:setup}

We frame both systems as iterative self-improvement on a fixed external problem pool with a deterministic final-answer verifier, rather than open-ended modification of code or reward objectives. All primary 1.5B training lineages initialize from the same pretrained \texttt{Qwen2.5-Math-1.5B} Base weights \cite{qwen2024math} and draw problems from the same 25,576-family pool constructed from \texttt{NuminaMath-1.5} \cite{numina2025dataset}; thereafter, ScafRSI inherits merged winner weights across generations, whereas MinRSI keeps the base weights frozen and carries its LoRA adapter, optimizer, and curriculum state continuously. Within that pool, 21,396 families, or 83.66\%, carry the \texttt{cn\_k12} source tag and 3,809 families, or 14.89\%, carry \texttt{cn\_contest}. Source tags are distinct from prompt script: 174 prompts contain Chinese characters while 25,402 do not. For reinforcement learning, we quarantine 84 families with unreliable reference answers at initialization, leaving 25,492 eligible families. No dedicated coding datasets or curated tool demonstrations are added.

\subsection{Two Contrasting Recursive Designs from a Shared Base}

\paragraph{ScafRSI: four-action supervised self-training.}
ScafRSI is a structured supervised self-improvement loop run across three independent seeds over twenty-two generations, labeled M1 through M22. At each generation, the active parent model samples two responses per family across 12,000 families. Four competing actions construct 2,000-item supervised training sets. Action~A, \texttt{self\_uniform}, takes verified self-generated solutions from families with at least one correct draw. Action~B, \texttt{self\_boundary}, takes verified self-generated solutions from families with exactly one correct draw. Action~C, \texttt{ref\_failure}, takes original reference solutions on families where both draws fail. Action~D, \texttt{mixed\_replay}, blends 1,000 self-generated solutions with 1,000 failed reference solutions at M1, and from M2 onward blends 1,000 self-generated solutions, 500 failed reference solutions, and 500 replays of earlier winning targets. Each feasible candidate trains for one epoch of 63 AdamW steps from the same merged parent weights, with a freshly initialized LoRA adapter and optimizer for each candidate. The candidate achieving the highest integer score on the fixed 481-problem validation set is greedily selected as the next parent, with deterministic tie-breaking in the order A, B, C, D. Negative-gain winners are permitted, allowing evolution to continue across generations. Across three seeds, 262 of 264 candidate slots execute and yield 66 sequential winners (Appendix~\ref{app:scaf}).

\paragraph{MinRSI: outcome-only reinforcement learning.}
MinRSI removes multi-action competition, reference solutions, trajectory replay, supervised warm-up, teacher distillation, learned reward models, full-parameter updates, and explicit shaping rewards for code, formatting, or length. Starting from the raw base weights, MinRSI trains 36.93 million LoRA parameters ($r=32$, $\alpha=64$, dropout 0) across all seven linear projections of the 28 transformer blocks, representing approximately 2.34\% of the 1.58 billion total runtime parameters including the frozen backbone. Each generation $g \in \{1,\dots,15\}$ samples 2,000 distinct problem families without replacement, generates $G=8$ on-policy rollouts per family ($T=1.0$, top-$p=1.0$, 16,000 rollouts per generation), grades only final-answer correctness $r_i \in \{0,1\}$ via a rule-based verifier, and applies 125 Dr.\ GRPO \cite{liu2025drgrpo} updates over a nominal minibatch of 16 families per step with group-mean centering, clipping $\epsilon=0.2$, and fixed 3,000-token normalization scaled by the number of reliable families in the step (Appendix~\ref{app:minrsi}), using AdamW ($\text{lr}=10^{-5}$, $\beta_1=0.9$, $\beta_2=0.95$, zero weight decay), and zero KL penalty. LoRA weights, AdamW optimizer state, random-number state, and curriculum history carry continuously from generation $g$ to $g+1$. Under dynamic selection, each 2,000-family quota targets 50\% intermittently solved families, 25\% uniform exploration, and 25\% previously solved families whose latest group scored zero, backfilling shortfalls uniformly. The dynamic curriculum initializes from the same pre-training M0 dual-sample difficulty observations used at baseline, while every model weight, optimizer state, and rollout belongs independently to MinRSI (Appendix~\ref{app:minrsi}).

\subsection{Orthogonal Controls and the Shared R5 Fork}

Three controlled comparisons probe curriculum, reward-assignment, and environment effects:
\begin{enumerate}[leftmargin=1.5em,itemsep=2pt,topsep=2pt]
\item \textbf{Uniform-sampling control.} A single fifteen-generation lineage matches Seed~1's random seed and 1,875-update budget while sampling all 2,000 families per generation uniformly without replacement.
\item \textbf{Within-group reward-shuffling control.} Over generations R0--R5, spanning 625 updates and 80,000 planned rollouts, we replay the exact ordered prompt sequence of the uniform arm, compute true binary rewards for every rollout group, and randomly permute the eight rewards inside each group before advantage computation. This breaks response-level correctness alignment while preserving group reward counts and mixed-group incidence \cite{shao2026spurious}.
\item \textbf{Shared R5 environment fork.} We selected R5 for the original Seed~1 fork during the early rise in code use, before the Seed~1 Text-R15 endpoint was available. We subsequently applied the same R5 fork protocol to Seeds~2 and~3, forking all three dynamic seeds at generation~5, step~625 into parallel text-only and live-Python continuations, denoted Online TIR. Checksum verification confirms identical adapter weights, manifests, and AdamW/RNG states across all three parent--child pairs at step~625 (Appendix~\ref{app:fork}). In formal Online TIR training, trajectories execute up to four Python turns inside isolated per-trajectory Docker/runc containers (4\,s timeout per execution, 384\,MiB memory and memory-swap limit; Appendix~\ref{app:minrsi}), injecting execution output into context while masking observation tokens from the policy gradient. All three online seeds complete R6--R15, and Seed~1 extends to R17 to probe stability past the performance plateau.
\end{enumerate}

\subsection{Unified Evaluation, Budget Constraints, and Scoring Protocol}

We evaluate all formal mathematical models under a fixed 3,000-token inference budget per trajectory, including both model-generated action tokens $A$ and, in tool-integrated runs, injected tool observations $O$, such that $A + O \le 3{,}000$. The same inference budget and budget-termination scoring rule apply to all 27 evaluated mathematical configurations, including external baselines. A separate 4,096-token context limit constrains the combined length of the encoded input prompt $P$, including native chat-template tokens where applicable, and the reasoning trajectory, $P + A + O \le 4{,}096$. The effective trajectory budget is therefore $B_{\text{eff}} = \min(3{,}000,\, 4{,}096 - P)$, reducing the available inference budget only when the input prompt exceeds 1,096 tokens. In Text-RSI, the inference budget is occupied solely by model-generated tokens ($O = 0$); in TIR modes, model actions and tool observations share the same trajectory budget. Mean response length and token efficiency are measured exclusively using model-generated action tokens $A$, with token efficiency reported as confirmed correct answers per million action tokens. This unified 3,000-token protocol governs all formal internal and external mathematical evaluations and is distinct from ScafRSI's historical native 2,048-token learning-curve tracking, our fixed-panel exact entropy diagnostic ($128\times 8$, $T=1.0$, top-$p=1.0$), and the native evaluation protocols used for non-mathematical capability retention in Appendix~\ref{app:retention}.

Longitudinal internal evaluation tracks Unified Audit, a fixed set of 5,292 greedy problems graded by a rule-based math verifier under the 3,000-token inference budget and 4,096-token context limit; 5,291 problems receive the full 3,000-token budget, while one unusually long prompt receives an effective budget of 2,756 tokens under the 4,096-token context limit. Across generations, we label ScafRSI checkpoints M0--M22 and MinRSI checkpoints R0--R15, with R0 denoting the shared M0 base initialization and Seed~1 Online TIR extending to R16--R17. For direct comparison with ScafRSI, we evaluate all three ScafRSI M22 endpoints, all three MinRSI R15 endpoints, M0, and a separate single-seed M22-init + 3RL pilot under this identical A100 greedy protocol. We report both the full 5,292-problem Unified Audit and its nested 3,889-problem ShadowAudit subset, which excludes all items that participated in ScafRSI's 481-problem validation set.

Formal cross-model mathematical generalization spans 27 evaluated configurations across 24 benchmark views and 512,190 valid trajectories, comprising 14,810 unique greedy problems and 4,160 competition draws per configuration. Competition evaluation covers 130 problems across AMC~2023 and AIME~2024--2026 using 32 sampled draws per problem ($T=1.0$, top-$p=1.0$). Competition Avg@32 averages confirmed correctness across all 4,160 draws, whereas Pass@1, Pass@8, and Pass@32 measure empirical problem-level coverage: the fraction of the 130 problems with at least one confirmed correct solution among the fixed first $K \in \{1, 8, 32\}$ draws rather than an unbiased combinatorial estimator over all 32 draws. All 27 configurations use their native prompt templates under the shared 3,000-token inference budget. Both first-seed Text-RSI and Online TIR R15 checkpoints were fixed before scoring began for the formal external benchmark suite. The recorded MinRSI training, curriculum, and stopping procedures did not use formal external benchmark scores, although external evaluation overlapped with later seed replications and the R16--R17 stability extension. Earlier MATH-derived and AIME~2025/2026 development exposures are documented in our overlap audits and accounted for in the Strict-Clean mask (Appendix~\ref{app:corpus}). Training rewards and longitudinal internal evaluations rely exclusively on rule-based answer verification. In contrast, external mathematical answers are semantically adjudicated primarily using \texttt{qwen3.8-flash}, with selected follow-up reviews using \texttt{qwen4-max} in the initial evaluation wave and \texttt{qwen3.8-max} in a subsequent wave. The final four configurations use \texttt{qwen3.8-flash} for newly requested API judgments, alongside exact historical label reuse and offline adjudication. The external judge evaluates only final-answer mathematical equivalence rather than intermediate reasoning, presentation, or strategy; uniform budget-termination rules take precedence over semantic adjudication, and the external judge serves solely for post-training measurement without participating in training rewards, policy updates, or teacher distillation.

All primary mathematical results follow a common conservative scoring rule. Trajectories that exhaust the inference budget receive a score of zero. Across the external suite, 51,256 trajectories terminate due to budget constraints, including 51,236 model-generation terminations and 20 tool-observation budget overflows. Of the 512,190 external trajectories, 334 non-budget cases remain unresolved, yielding binary verdict coverage of 99.93\%. Confirmed accuracy divides the number of confirmed correct responses by the full fixed denominator. Unresolved responses receive no credit but retain their unresolved status. The corresponding adjudication upper bound additionally includes unresolved responses in the numerator over the same denominator. Across seeds, we report the arithmetic mean and sample standard deviation of unrounded confirmed accuracies, separately from adjudication bounds.

To assess sensitivity to identified training and development-set overlaps, we report four evaluation masks: Full (14,810 unique greedy problems), RL-Clean (12,361, excluding confirmed or unresolved RL training overlaps), and two subsets constructed from RL-Clean---Strict-Clean (7,341, additionally excluding current and historical development-evaluation exposure overlaps) and Dedup 8,631 (8,631, removing 3,729 direct Unified Audit duplicates and one audited cross-lingual duplicate). Appendix~\ref{app:corpus} describes the mask construction, and Appendix~\ref{app:external} provides the complete evaluation results.

\paragraph{Resource availability.}
Training code, evaluation configurations, analysis scripts, and aggregate experimental results will be made publicly available upon the release of this preprint (\url{https://github.com/TheKingOfFPS/MinRSI}). We will release all 97 distinct MinRSI generation checkpoints (\url{https://huggingface.co/YuxiangLu/MinRSI-1.5B}) to facilitate independent longitudinal analysis of reasoning behavior, strategy evolution, and training stability. The 97 checkpoints comprise 45 Dynamic Text checkpoints across three seeds, 32 post-fork Online TIR checkpoints, 15 Uniform checkpoints, and 5 within-group reward-shuffled checkpoints, without duplicating the shared base weights or shared fork ancestors. We do not release ScafRSI weights, optimizer states, training corpora, or full historical rollouts; accordingly, checkpoint publication supports direct post-hoc evaluation and probing across every generation rather than bit-exact replay of the original training runs.

\section{Minimalist Self-Improvement Across Three Dimensions of Complexity}
\label{sec:c1}

We now test whether sustained capability growth requires heavy training design complexity, training compute complexity, or inference compute complexity, progressing from the structured ScafRSI baseline through MinRSI's training efficiency, curriculum ablation, external generalization, and finite-budget inference efficiency.

\subsection{Training Design Complexity: From Scaffolded Self-Training to Outcome-Only RL}
\label{sec:c1_design}

On its native 2,048-token ShadowAudit panel of 3,967 problems, ScafRSI demonstrates that elaborate supervised self-training can avoid collapse over twenty-two generations (Figure~\ref{fig:c1}A, top). Across three seeds, accuracy rises from 30.07\% at M0 to 57.17\%, 60.27\%, and 59.24\% at M22, while maximum drawdowns below prior peaks remain between 0.43 and 1.97\pp. Progress is concentrated in the first half of training. Generations M1--M11 add 21.00, 24.68, and 22.94\pp, whereas generations M12--M22 add only 6.10, 5.52, and 6.23\pp, demonstrating pronounced diminishing marginal gains without asserting a strict zero-slope asymptote. Across all 66 winning generations, Action~B wins 28 times, Action~A wins 23 times, Action~D wins 15 times, and pure reference-solution training in Action~C never wins.

Measuring exact full-vocabulary token-weighted Shannon entropy on a fixed 128-problem, 8-draw diagnostic panel at temperature~1 and top-$p=1$ reveals a sharp distributional shift accompanying ScafRSI's deceleration (Figure~\ref{fig:c1}A, bottom). From 0.4236\,nats at M0, entropy rises briefly at M1 across all three seeds to 0.4801, 0.4634, and 0.4428\,nats, then contracts sharply to 0.0871, 0.0551, and 0.0977\,nats by M22, averaging 0.0800\,nats despite occasional mid-horizon rebounds. For descriptive context, official \texttt{Instruct-CoT} registers 0.2235\,nats on the same 128 problems under its official chat template rather than our raw-prompt protocol, so this reference is descriptive rather than a same-template comparison. Low entropy does not by itself prove that exploration capacity is exhausted. Even so, this sharp contraction in ScafRSI, together with an exploratory single-seed M22-init + 3RL pilot that was terminated after 375 updates (Appendix~\ref{app:scaf}), motivates testing whether supervised warm-up and four-action selection are necessary at all.

\fig{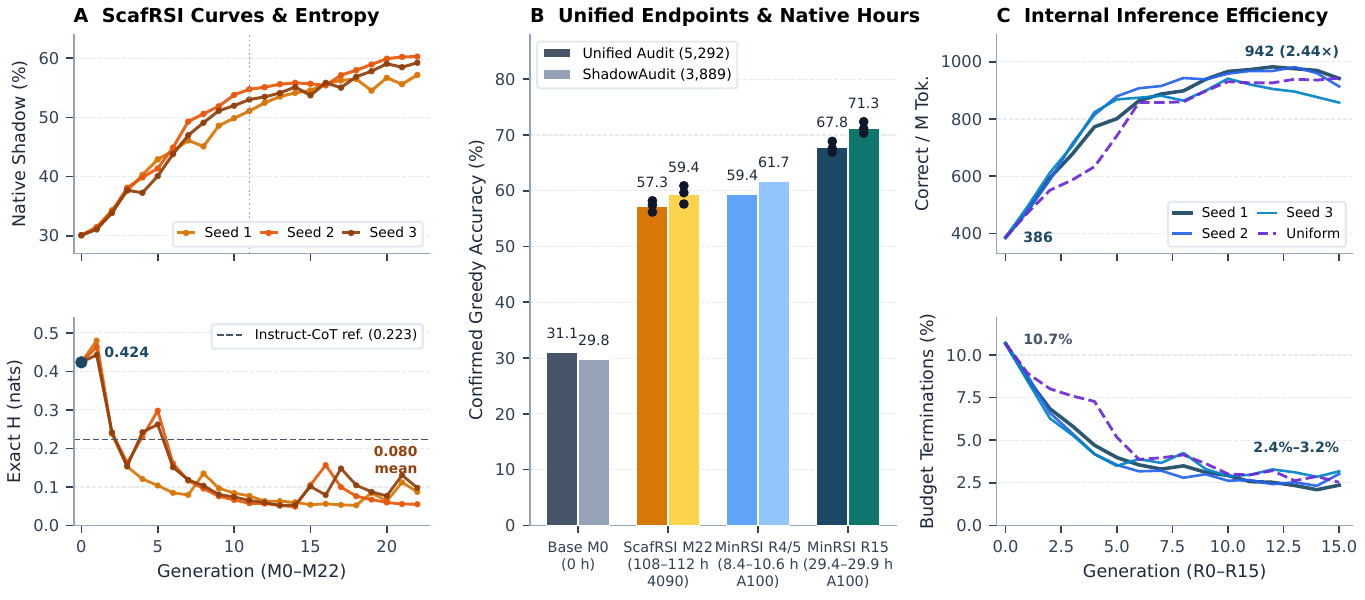}{1.00}{\label{fig:c1}\textbf{Minimalist self-improvement across design, training-compute, and inference-compute complexity.} \textbf{A}: Three-seed ScafRSI accuracy on native ShadowAudit ($n=3{,}967$, top) alongside exact full-vocabulary Shannon entropy on the $128\times 8$ diagnostic panel (bottom), which contracts from 0.424 to a mean of 0.080\,nats at M22; the dashed 0.223\,nat line marks official \texttt{Instruct-CoT} under its native chat template as a descriptive reference. \textbf{B}: Unified A100 greedy endpoint accuracy on Unified Audit ($n=5{,}292$) and ShadowAudit ($n=3{,}889$) with individual seed markers and unnormalized native device-hours across RTX 4090 and A100-40GB hardware. \textbf{C}: Unified Audit token efficiency and budget termination rate across three dynamic seeds and the Uniform control trained without length penalties.}

Evaluating both methods under the unified A100 greedy protocol answers this question directly (Table~\ref{tab:c1-endpoints} and Figure~\ref{fig:c1}B; full R0--R15 accuracy trajectories appear in Figure~\ref{fig:app-diag}A). Starting from the shared M0 baseline of 31.08\% on Unified Audit and 29.80\% on ShadowAudit, the three ScafRSI M22 checkpoints average 57.28\% $\pm$ 1.02\pp\ on Unified Audit and 59.39\% $\pm$ 1.65\pp\ on ShadowAudit. Running outcome-only MinRSI directly from the raw base model without SFT, teacher supervision, reference solutions, replay, or full-parameter tuning reaches 67.78\% $\pm$ 0.99\pp\ on Unified Audit and 71.28\% $\pm$ 1.04\pp\ on ShadowAudit at R15. Those endpoints exceed ScafRSI M22 by 10.51\pp\ on Unified Audit and 11.89\pp\ on ShadowAudit.

We next test whether MinRSI's remaining design component, dynamic difficulty sampling, is necessary for long-horizon growth. Under the exact same random seed and 1,875-update budget as dynamic Seed~1, the Uniform-sampling control trails slightly at R5, scoring 56.42\% versus 58.45\%, then climbs steadily to 68.42\% across 3,621 solved items at R15. That endpoint lies just 23 questions, or 0.43\pp, below dynamic Seed~1 at 68.86\%, and exceeds dynamic Seeds~2 and~3 at 67.57\% and 66.91\%, while exposing 17,997 unique families versus 12,151 under dynamic selection. Because Uniform is a single replicate, we do not claim statistical equivalence or that curricula are universally unnecessary. Rather, this control demonstrates that adaptive curricula are not required to sustain fifteen-generation learning in this setting. More broadly, our design claim is one of sufficiency: complex supervised scaffolds can still have value, yet none of the removed components are prerequisites for the sustained growth observed here.

\begin{table}[htbp]
\centering
\caption{\textbf{Unified endpoint accuracy and native training device-hours for ScafRSI versus MinRSI.} All checkpoints are evaluated under the A100 greedy protocol and 3,000-token inference budget on Unified Audit ($n=5{,}292$) and nested ShadowAudit ($n=3{,}889$). ScafRSI totals sum closed RTX 4090 search jobs, whereas MinRSI totals sum single-GPU A100-40GB main-process wall hours including generation-end evaluation; native device-hour ratios are not equal-FLOPs speedups. $^{\dagger}$Exploratory pilot initialized from Seed~1 M22 (Appendix~\ref{app:scaf}).}
\label{tab:c1-endpoints}
\small
\begingroup\setlength{\tabcolsep}{3.5pt}\resizebox{\linewidth}{!}{\begin{tabular}{@{}lrrrrl@{}}
\toprule
System / Lineage & Unified Audit & ShadowAudit & Full Training Cost & Attainment vs.\ Mean & Notes \\
 & ($n=5{,}292$) & ($n=3{,}889$) & (Native Device-h) & (Native Device-h, \%) & \\
\midrule
Base M0 (\texttt{Qwen2.5-Math-1.5B}) & 31.08\% (1,645) & 29.80\% (1,159) & 0.00 & --- & Shared initialization \\
\midrule
ScafRSI M22 (Seed 1) & 56.18\% (2,973) & 57.62\% (2,241) & 111.50 RTX 4090$\cdot$h & --- & 4-action greedy search \\
ScafRSI M22 (Seed 2) & 58.20\% (3,080) & 60.89\% (2,368) & 108.02 RTX 4090$\cdot$h & --- & 4-action greedy search \\
ScafRSI M22 (Seed 3) & 57.45\% (3,040) & 59.66\% (2,320) & 109.09 RTX 4090$\cdot$h & --- & 4-action greedy search \\
\textbf{ScafRSI M22 Mean $\pm$ SD} & \textbf{57.28\% $\pm$ 1.02} & \textbf{59.39\% $\pm$ 1.65} & 108.02--111.50 (4090) & --- & 262 candidate fits, 66 winners \\
\midrule
MinRSI R15 Dynamic (Seed 1) & 68.86\% (3,644) & 72.38\% (2,815) & 29.62 A100$\cdot$h & R5 (10.55 h, 9.47\%) & Own-seed: R4 (7.59\%) \\
MinRSI R15 Dynamic (Seed 2) & 67.57\% (3,576) & 71.12\% (2,766) & 29.42 A100$\cdot$h & R4 (8.41 h, 7.79\%) & Own-seed: R4 (7.79\%) \\
MinRSI R15 Dynamic (Seed 3) & 66.91\% (3,541) & 70.33\% (2,735) & 29.91 A100$\cdot$h & R4 (8.49 h, 7.78\%) & Own-seed: R4 (7.78\%) \\
\textbf{MinRSI R15 Mean $\pm$ SD} & \textbf{67.78\% $\pm$ 0.99} & \textbf{71.28\% $\pm$ 1.04} & 29.42--29.91 (A100) & 7.78\%--9.47\% (native h) & $+10.51$ / $+11.89$\pp\ vs.\ ScafRSI \\
MinRSI R15 Uniform (Seed 1) & 68.42\% (3,621) & --- & 28.18 A100$\cdot$h & --- & $-0.43$\pp\ vs.\ Dynamic Seed 1 \\
\midrule
Pilot: M22-init + 3RL (Seed 1)$^{\dagger}$ & 59.86\% (3,168) & 62.59\% (2,434) & 375 steps & --- & 1 unresolved; stopped at gen 3 \\
\bottomrule
\end{tabular}
}\endgroup
\end{table}

\subsection{Training Compute Complexity and External Generalization}
\label{sec:c1_compute}

Removing external design scaffolds also lowers the training compute footprint substantially. Across the three ScafRSI seeds, completing twenty-two generations of four-action search requires 111.50, 108.02, and 109.09 RTX 4090 device-hours, including shared parent dual-sampling, candidate fitting, export, and selection (Appendix~\ref{app:scaf}). On a single NVIDIA A100-PCIE-40GB GPU, MinRSI first matches or surpasses the three-seed ScafRSI M22 mean at generation~5 for Seed~1 in 10.55 A100-hours and at generation~4 for Seeds~2 and~3 in 8.41 and 8.49 A100-hours, with identical attainment generations on both Unified Audit and ShadowAudit (Table~\ref{tab:c1-endpoints}). Measured against each seed's complete ScafRSI search ledger, MinRSI attains the common ScafRSI mean in 7.78\%--9.47\% of ScafRSI's reported native device-hours, and attains its corresponding own-seed ScafRSI endpoint at generation~4 in 7.59\%--7.79\%. Continuing all the way to R15 requires 29.62, 29.42, and 29.91 occupied A100-hours across the three dynamic text-only seeds (of which 24.06, 23.94, and 24.35 hours are update step clocks excluding generation-end evaluation) and 28.18 occupied A100-hours for Uniform. Every complete fifteen-generation text-only lineage therefore finishes in under 30 A100-hours, representing 26.57\%--27.42\% of ScafRSI's reported native device-hours. Online TIR incurs additional post-fork execution and training hours beyond the shared R0--R5 prefix (Appendix~\ref{app:minrsi}). We report all ratios strictly in native device-hours because RTX 4090 and A100-40GB GPUs differ in throughput, memory bandwidth, and workflow structure, and we do not claim equal-FLOPs or equal-dollar speedups.

\begin{table}[htbp]
\centering
\caption{\textbf{External mathematical generalization under the shared 3,000-token inference budget.} All 27 configurations use native templates with budget terminations scored zero. MinRSI rows report three-seed R14 mean $\pm$ sample SD; \texttt{Instruct-CoT} and \texttt{Instruct-TIR} evaluate the same official \texttt{Qwen2.5-Math-1.5B-Instruct} checkpoint under native CoT and TIR modes. Individual benchmarks and Competition Avg@32 / Pass@32 use the Full mask; RL-Clean ($n=12{,}361$) and Dedup 8,631 ($n=8{,}631$) control training and development overlap. Mean Tok.\ and Term.\ (\%) report Full greedy action tokens and budget termination rate; complete 27-configuration rosters with adjudication bounds appear in Appendix~\ref{app:external}.}
\label{tab:external}
\small
\begingroup\setlength{\tabcolsep}{2.2pt}\resizebox{\linewidth}{!}{\begin{tabular}{@{}lrrrrrrrrrrrr@{}}
\toprule
Model / Configuration & Full & RL-Clean & Dedup & GSM8K & MATH & Minerva & Olym. & MMLU-M & Comp. & Comp. & Mean & Term. \\
 & (14,810) & (12,361) & (8,631) & (1,319) & (4,999) & (272) & (675) & (1,063) & Avg@32 & Pass@32 & Tok. & (\%) \\
\midrule
M0 Base 1.5B & 43.60 & 43.88 & 44.98 & 43.21 & 41.97 & 18.75 & 12.44 & 51.27 & 4.35 & 35.38 & 628 & 9.4 \\
MinRSI R14 Text-RSI, Native Text (3-seed) & 67.40$\pm$0.75 & 69.82$\pm$0.51 & 68.64$\pm$0.29 & 83.17$\pm$0.42 & 72.34$\pm$1.08 & 42.52$\pm$1.29 & 37.43$\pm$0.48 & 74.57$\pm$3.07 & 21.12$\pm$0.41 & 55.38$\pm$3.08 & 635 & 2.4 \\
MinRSI R14 Text-RSI, Zero-shot TIR (3-seed) & 69.46$\pm$0.83 & 72.21$\pm$0.63 & 70.45$\pm$0.40 & 85.92$\pm$0.34 & 75.79$\pm$1.20 & 48.77$\pm$2.50 & 42.77$\pm$1.97 & 74.69$\pm$3.41 & 23.53$\pm$1.14 & 61.28$\pm$1.60 & 643 & 2.6 \\
MinRSI R14 Online TIR, Tool-Off (3-seed) & 65.27$\pm$0.52 & 66.97$\pm$0.32 & 66.07$\pm$0.40 & 77.79$\pm$0.15 & 69.21$\pm$0.51 & 35.54$\pm$1.18 & 34.62$\pm$0.84 & 76.67$\pm$2.85 & 20.10$\pm$0.06 & 52.05$\pm$2.35 & 633 & 1.6 \\
\textbf{MinRSI R14 Online TIR, Tool-On (3-seed)} & 71.53$\pm$0.64 & 74.21$\pm$0.50 & 71.97$\pm$0.52 & 85.44$\pm$0.77 & 78.96$\pm$0.61 & 49.14$\pm$2.99 & 46.77$\pm$0.67 & 78.55$\pm$2.95 & 26.98$\pm$0.48 & 63.33$\pm$1.60 & 657 & 2.3 \\
\midrule
Qwen2.5-Math-1.5B-Instruct CoT & 70.85 & 73.95 & 72.68 & 85.29 & 76.24 & 43.75 & 42.37 & 82.78 & 20.34 & 48.46 & 550 & 1.7 \\
Qwen2.5-Math-1.5B-Instruct TIR Tool-Off & 60.03 & 61.64 & 62.00 & 66.87 & 61.23 & 33.09 & 34.96 & 77.33 & 13.15 & 43.08 & 645 & 2.4 \\
Qwen2.5-Math-1.5B-Instruct TIR Tool-On & 71.72 & 75.21 & 73.11 & 84.31 & 79.64 & 42.65 & 49.63 & 81.47 & 22.48 & 54.62 & 661 & 2.7 \\
Oat-Zero-1.5B & 69.95 & 72.13 & 70.12 & 84.08 & 76.34 & 41.54 & 37.33 & 82.22 & 23.44 & 46.92 & 609 & 1.8 \\
ToRL-1.5B Tool-Off & 63.92 & 65.06 & 64.79 & 75.44 & 66.13 & 36.03 & 31.26 & 81.00 & 20.99 & 48.46 & 670 & 0.8 \\
ToRL-1.5B Tool-On & 74.01 & 76.65 & 74.44 & 85.67 & 81.36 & 50.74 & 50.81 & 85.70 & 35.67 & 65.38 & 675 & 1.1 \\
\midrule
DeepScaleR-1.5B-Preview & 63.35 & 65.72 & 63.46 & 79.00 & 70.25 & 32.72 & 29.63 & 74.41 & 14.42 & 29.23 & 1865 & 31.2 \\
TINA-DeepScaleR-1.5B & 52.75 & 54.69 & 54.06 & 73.69 & 55.83 & 26.10 & 20.74 & 62.37 & 9.54 & 26.15 & 2066 & 42.0 \\
DeepSeek-R1-Distill-Qwen-1.5B & 50.80 & 52.71 & 52.21 & 73.01 & 53.49 & 23.53 & 19.41 & 60.77 & 8.89 & 24.62 & 2111 & 44.1 \\
Qwen3-1.7B (Thinking) & 48.49 & 46.68 & 49.61 & 76.57 & 39.75 & 21.32 & 9.93 & 63.41 & 6.25 & 12.31 & 2294 & 49.5 \\
Qwen2.5-Math-7B Base & 55.49 & 54.36 & 54.92 & 59.06 & 53.47 & 23.16 & 17.63 & 68.30 & 5.96 & 36.15 & 629 & 7.1 \\
\bottomrule
\end{tabular}
}\endgroup
\end{table}

The capability gains achieved by MinRSI extend well beyond the internal development set (Table~\ref{tab:external}). Under the shared 3,000-token inference budget, three-seed Text-RSI at R14 improves Full greedy accuracy ($n=14{,}810$) by $23.80 \pm 0.75$\pp\ over M0 to reach $67.40\% \pm 0.75$\pp, while Online TIR in Tool-On mode reaches $71.53\% \pm 0.64$\pp. Substantial capability gains persist after removing identified training matches and development-set overlaps: on Dedup 8,631, Native Text averages $68.64\% \pm 0.29$\pp\ and Online TIR Tool-On averages $71.97\% \pm 0.52$\pp, with Strict-Clean scores of 69.59\% and 72.60\% detailed in Appendix~\ref{app:external}.

These gains are notable given the predominantly K12 training source tags. MinRSI transfers across difficulty tiers and scripts to university-level mathematics, competition problems, and Chinese-language benchmarks. On Minerva Math, three-seed Online TIR Tool-On averages $49.14\% \pm 2.99$\pp, surpassing both official \texttt{Instruct-CoT} (43.75\%) and \texttt{Instruct-TIR Tool-On} (42.65\%). Across the four competition suites under the shared inference budget, Online TIR Tool-On reaches $26.98\% \pm 0.48$\pp\ Avg@32 and $63.33\% \pm 1.60$\pp\ Pass@32, exceeding official \texttt{Instruct-TIR Tool-On} by 4.50\pp\ in Avg@32 and 8.72\pp\ in Pass@32, including gains on AIME~2026 under the Full mask (Appendix~\ref{app:external}). Even though only 174 of the 25,576 training prompts contain Chinese characters, Chinese benchmarks also improve substantially: on Dedup 8,631, GaoKao Math Cloze improves from 32.56\% at M0 to 77.91\% in Text-RSI Native Text and 78.29\% in Online TIR Tool-On at R14.

Despite its simpler training procedure, MinRSI approaches the overall performance of official instruction-tuned models. On Full greedy accuracy, three-seed Online TIR Tool-On trails official \texttt{Instruct-TIR Tool-On} by 0.19\pp\ (adjudication bound $-0.19$ to $-0.07$\pp), while Text-RSI Native Text trails official \texttt{Instruct-CoT} by 3.45\pp. Official models and \texttt{ToRL-1.5B Tool-On} (74.01\% Full greedy, $+2.48$\pp\ above Online TIR Tool-On) retain advantages on several benchmarks, including OlympiadBench and MMLU-STEM Math. Taken together, these results position MinRSI as a resource-efficient alternative rather than a uniformly superior reasoning model.

\paragraph{Cross-Domain Capability Retention.}
Despite fourteen generations of mathematical reinforcement learning without general-domain replay or explicit retention regularization, MinRSI largely preserves its non-target capabilities. Across three seeds of each training branch, accuracy decreases by less than 3\pp\ on four of the five non-mathematical accuracy benchmarks, with HellaSwag and MBPP remaining particularly stable. ARC-Challenge exhibits the largest benchmark-level degradation, declining by 3.04\pp\ in Text-RSI and 4.69\pp\ in Online TIR. Language-modeling perplexity increases modestly by approximately 4\% in both branches. These results indicate that substantial mathematical self-improvement is achievable without broad catastrophic forgetting across the evaluated domains, although domain-specific degradation remains more pronounced in the Online TIR branch. Complete results are provided in Appendix~\ref{app:retention}.

\subsection{Inference Compute Complexity and the DeepScaleR Three-Axis Contrast}
\label{sec:c1_inference}

The third dimension of complexity emerges at inference time. Across the fixed 5,292-item Unified Audit panel, MinRSI receives no length penalty or brevity incentive at any point in training. Yet all three dynamic seeds and the uniform control naturally become more concise as confirmed accuracy rises (Figure~\ref{fig:c1}C). In the representative Seed~1 lineage, mean greedy action length falls by 9.2\%, from 805.6 tokens at M0 to 731.2 tokens at R15. Over the same horizon, budget terminations fall from 10.68\% (565 problems) to 2.36\% (125 problems), and token efficiency rises $2.44\times$, from 385.85 to 941.74 confirmed answers per million action tokens. Seeds~2, 3, and Uniform reproduce this pattern, ending at 739.6, 780.6, and 725.5 mean tokens, 3.02\%, 3.17\%, and 2.53\% budget terminations, and 913.59, 857.24, and 943.09 confirmed answers per million action tokens. These token-efficiency metrics count model-generated action tokens and do not directly measure prefill overhead or end-user wall-clock latency.

\begin{table}[htbp]
\centering
\caption{\textbf{Three-axis complexity contrast between \texttt{DeepScaleR-1.5B-Preview} and MinRSI Text-R15 (Seed~1) under the 3K Token Budget.} Seed~1 Text-R15 is paired directly with its complete 29.62 A100-hour training ledger, while three-seed R14 averages remain primary in Table~\ref{tab:external}. Competition Pass@K reflects fixed first-$K$ empirical coverage (Section~\ref{sec:setup}). $^{\dagger}$Reported native device-hours from DeepScaleR's release blog \cite{luo2025deepscalerblog} and UC Berkeley technical report \cite{luo2025eecs} (A100-80GB across 8K--24K context stages) versus our single A100-40GB lineage; not an equal-FLOPs speedup.}
\label{tab:c1-deepscaler}
\small
\begingroup\setlength{\tabcolsep}{3.5pt}\resizebox{\linewidth}{!}{\begin{tabular}{@{}llrrl@{}}
\toprule
Complexity Axis & Metric (3K Token Budget) & DeepScaleR-1.5B & MinRSI Text-R15 (Seed 1) & Observed Contrast \\
\midrule
Training Design & Initialization \& recipe & R1-Distill, 8K--24K FullFT & Raw Base, LoRA $r{=}32$ & No distillation / warm-up \\
Training Compute & Reported device-hours$^{\dagger}$ & 3,800 A100-80GB$\cdot$h & 29.62 A100-40GB$\cdot$h & 0.78\% (128.3$\times$ fewer) \\
\midrule
Greedy Accuracy & Full ($n=14{,}810$) & 63.35\% (9,382) & \textbf{67.64\% (10,017)} & $+635$ items ($+4.29$\pp) \\
 & RL-Clean ($n=12{,}361$) & 65.72\% & \textbf{70.29\%} & $+4.56$\pp \\
 & Strict-Clean ($n=7{,}341$) & 64.34\% & \textbf{69.68\%} & $+5.34$\pp \\
 & Dedup 8,631 ($n=8{,}631$) & 63.46\% & \textbf{68.89\%} & $+5.43$\pp \\
\midrule
Competition & Avg@32 ($4{,}160$ draws) & 14.42\% & \textbf{21.49\%} & $+7.07$\pp \\
($130$ problems) & Pass@1 / Pass@8 & 14.62\% / 24.62\% & \textbf{27.69\% / 41.54\%} & $+13.08$ / $+16.92$\pp \\
 & Pass@32 ($n=130$) & 29.23\% (38) & \textbf{49.23\% (64)} & $+20.00$\pp\ ($+26$ problems) \\
\midrule
Inference Compute & Mean action tokens (Full) & 1,865.25 & \textbf{624.96} & $-66.5$\% shorter \\
 & Budget termination rate & 31.18\% & \textbf{2.22\%} & $-28.96$\pp\ fewer \\
 & Token efficiency (Corr./M tok) & 339.63 & \textbf{1,082.27} & \textbf{3.19$\times$} efficiency \\
\bottomrule
\end{tabular}
}\endgroup
\end{table}

\fig{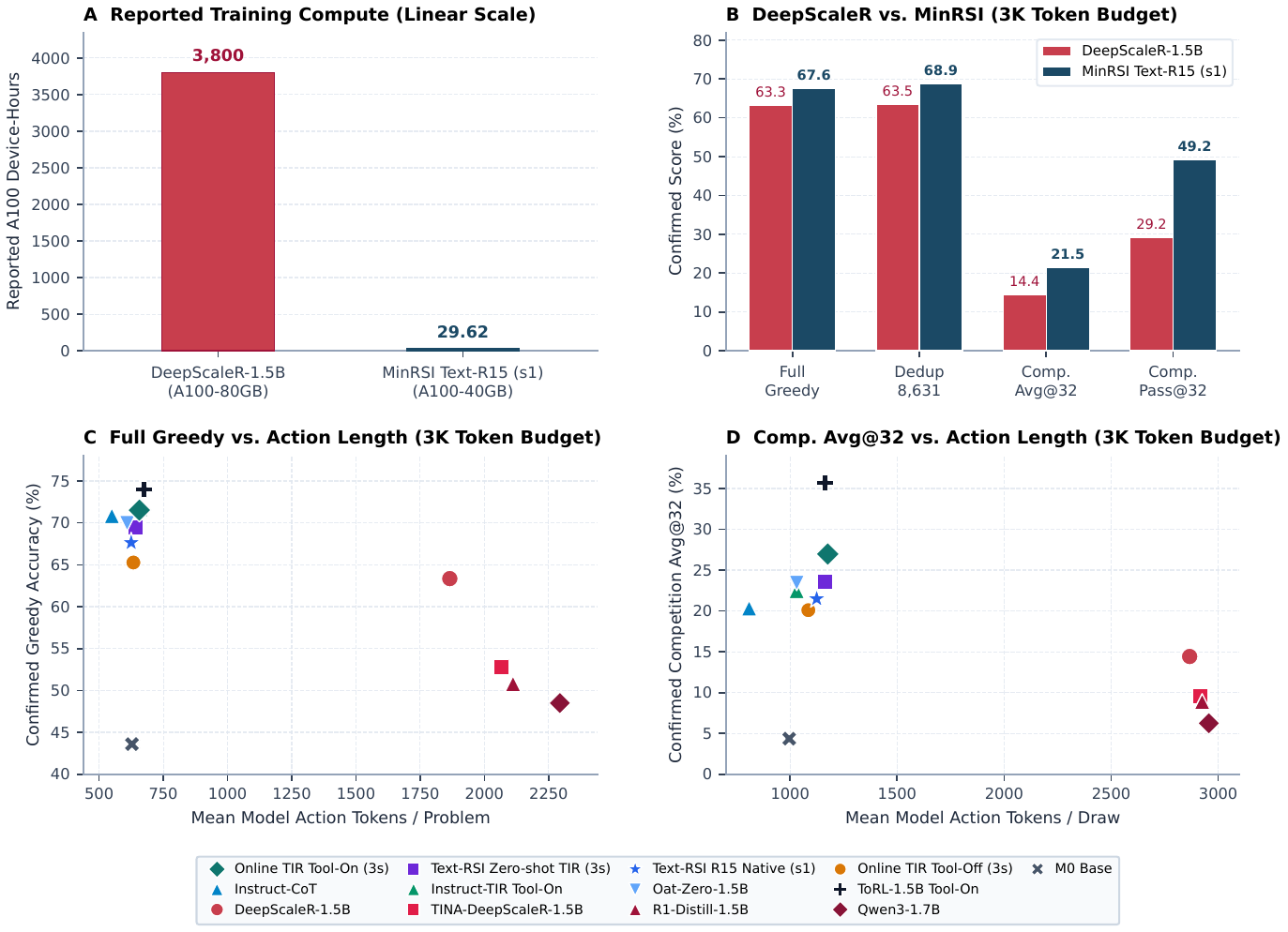}{1.00}{\label{fig:frontier}\textbf{Training compute, finite-budget capability, and inference efficiency under the 3K Token Budget.} \textbf{A}: Linear-scale vertical bars from zero contrasting reported training compute for \texttt{DeepScaleR-1.5B-Preview} (3,800 A100-80GB hours \cite{luo2025deepscalerblog,luo2025eecs}) and MinRSI Text-R15 Seed~1 (29.62 A100-40GB hours, or $128.3\times$ fewer unnormalized device-hours). \textbf{B}: Direct capability contrast between DeepScaleR and MinRSI Text-R15 Seed~1 across Full greedy ($n=14{,}810$), Dedup 8,631 ($n=8{,}631$), Competition Avg@32 ($4{,}160$ draws), and Competition Pass@32 ($n=130$). \textbf{C--D}: Full greedy accuracy and Competition Avg@32 versus mean action tokens across 13 evaluated systems sharing the grouped bottom legend, contrasting concise regimes (0.8\%--3.0\% greedy and 1.2\%--5.0\% competition budget terminations across individual MinRSI R14 configurations) against heavily truncated long-CoT baselines (31.2\%--49.5\% greedy and 85.4\%--93.8\% competition terminations).}

To anchor all three complexity axes against an external long-reasoning benchmark with both public compute documentation and an executable official checkpoint, Table~\ref{tab:c1-deepscaler} and Figure~\ref{fig:frontier}A--B compare \texttt{DeepScaleR-\allowbreak 1.5B-Preview} \cite{luo2025deepscalerblog,luo2025eecs} against our complete Seed~1 Text-R15 lineage. This pairing aligns endpoint accuracy directly with the complete 29.62 A100-hour training ledger, while three-seed R14 averages in Table~\ref{tab:external} remain our primary summary. DeepScaleR starts from the teacher-distilled \texttt{DeepSeek-R1-Distill-Qwen-1.5B}, runs full-parameter RL across staged 8K, 16K, and 24K context windows, and reports 3,800 A100-80GB GPU-hours \cite{luo2025deepscalerblog,luo2025eecs}. MinRSI starts from the raw 1.5B base model with rank-32 LoRA and runs on a single NVIDIA A100-PCIE-40GB GPU for 29.62 occupied A100-hours, representing roughly 0.78\% of DeepScaleR's reported native device-hours, or $128.3\times$ fewer device-hours. Because GPU memory tiers, staged sequence lengths, and workflow accounting differ across the two systems, this two-orders-of-magnitude ratio compares reported native device-hours rather than measuring a controlled equal-FLOPs speedup. Under the shared 3,000-token inference budget, MinRSI Text-R15 outperforms DeepScaleR across all four greedy masks, solving 635 additional problems on Full at 67.64\% versus 63.35\%. On the 130 competition problems, MinRSI Text-R15 raises Pass@32 by 20.00\pp, covering 64 versus 38 problems for 26 additional competition solutions. Simultaneously, it reduces mean Full greedy length by 66.5\%, from 1,865.25 to 624.96 tokens, lowers budget terminations from 31.18\% to 2.22\%, and achieves $3.19\times$ higher token efficiency at 1,082.27 versus 339.63 confirmed answers per million action tokens.

Figure~\ref{fig:frontier}C--D shows that this finite-budget trade-off extends across the broader long-reasoning family. Under the shared 3,000-token inference budget, \texttt{DeepSeek-R1-Distill-Qwen-1.5B}, \texttt{TINA-DeepScaleR-1.5B}, and \texttt{Qwen3-1.7B} in thinking mode average 2,066 to 2,294 action tokens on Full greedy with 41.99\% to 49.47\% budget terminations. Those terminations hold confirmed accuracy to 48.49\%--52.75\% and token efficiency to 211--255 confirmed answers per million action tokens. On competition draws, budget termination rates across the four long-CoT baselines including \texttt{DeepScaleR-1.5B-Preview} climb to 85.38\%--93.75\% (90.36\%--93.75\% across the latter three), compared with 1.20\%--4.95\% across all twelve individual MinRSI R14 configurations. Long-CoT models are designed for much larger generation windows and can unlock higher scores at 16K--32K tokens, so we make no claim beyond the shared 3,000-token inference budget. Within realistic finite budgets, however, these findings support a unified conclusion: lower training design complexity, lower training compute complexity, and lower inference compute complexity can all accompany higher delivered accuracy.

\FloatBarrier
\section{Autonomous Scaffolding Dynamics in Text-Only RSI}
\label{sec:c2}

Having removed external training scaffolds, we next examine what behavioral structure emerges inside the policy itself when trained solely on final-answer correctness without a Python interpreter.

\subsection{Four Complementary Inverted-U Views of Strategy Expansion and Retreat}
\label{sec:c2_four_u}

Early in text-only training, despite the absence of a code executor, dedicated coding datasets, or code rewards, MinRSI rapidly amplifies latent programmatic priors inherited from \texttt{Qwen2.5-Math-1.5B} Base. We measure this behavior via the Python code generation rate, operationally defined as the fraction of responses containing a Python fenced code block under our evaluation parser. On the 5,292-item Unified Audit panel, Python code generation rises from 40.27\% at M0 to peaks of 85.53\%--89.63\% around generations R5--R6 across all three dynamic seeds and the uniform control (Figure~\ref{fig:four_u}A). Under naive policy reinforcement, a rewarded strategy might be expected to climb toward saturation. Instead, every text-only lineage reverses course. After reaching their respective peaks, all four text-only lineages reduce Python code generation by 19.26--29.16 percentage points. Mathematical accuracy nevertheless improves by 4.44--6.48 percentage points over the same post-peak intervals.

\fig{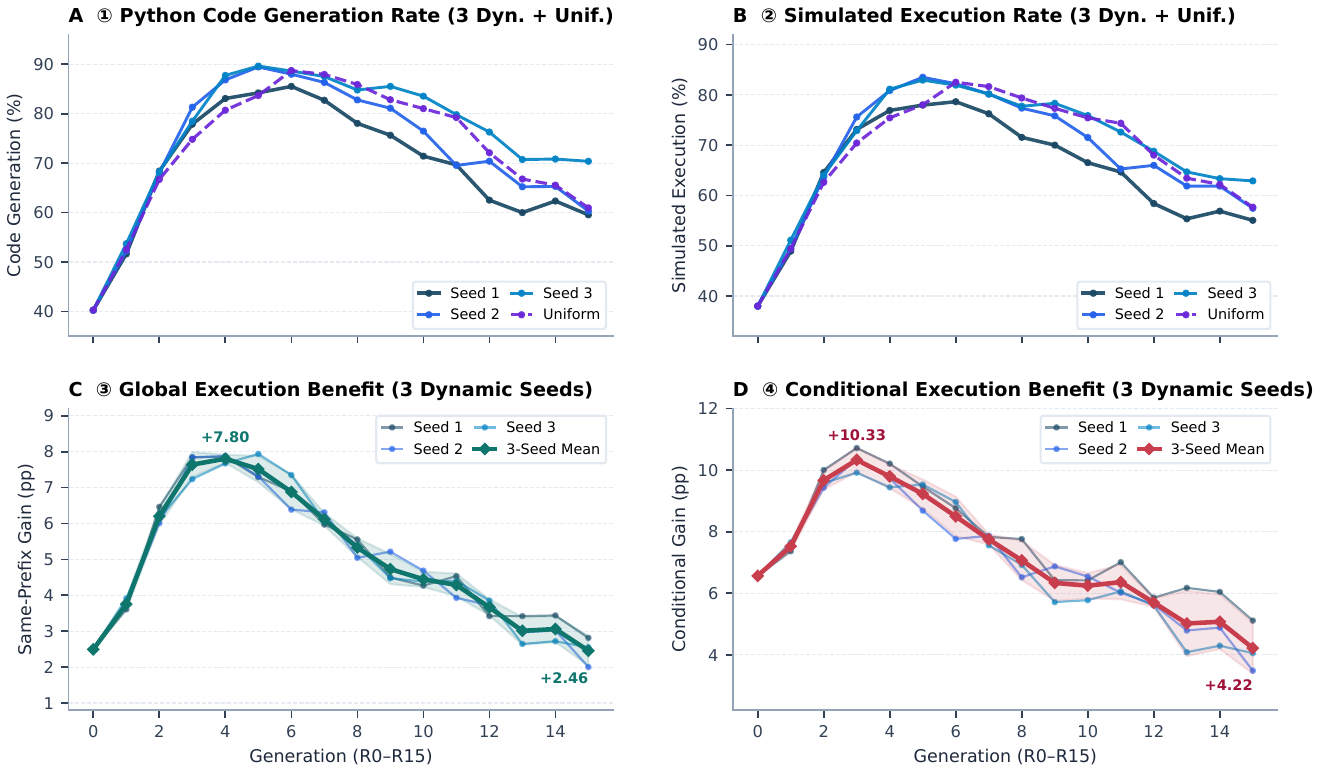}{0.99}{\label{fig:four_u}\textbf{Four inverted-U views of autonomous scaffolding dynamics across R0--R15 on Unified Audit ($n=5{,}292$).} \textbf{A--B}: Across three dynamic seeds and the Uniform control, Python Code Generation Rate peaks at 85.5\%--89.6\% at R5--R6 before receding 19.3--29.2\pp, while Simulated Execution Rate peaks at 78.6\%--83.5\% before receding 20.0--26.1\pp\ as accuracy continues to rise. \textbf{C--D}: Global Execution Benefit across all 5,292 items and Conditional Execution Benefit on naturally triggered items are measured across the three dynamic seeds (shaded bands show $\pm 1$ sample SD), peaking earlier at R4--R5 ($+7.80 \pm 0.11$\pp) and R3 ($+10.33 \pm 0.40$\pp) before declining to $+2.46$ and $+4.22$\pp\ at R15.}

To distinguish superficial formatting drift from a deeper reorganization of how the policy relies on code, Figure~\ref{fig:four_u} pairs two strategy-usage metrics measured across all three dynamic seeds and the uniform control with two real execution-utility metrics measured across the three dynamic seeds, with full per-generation tables in Appendix~\ref{app:strategy}:
\begin{enumerate}[leftmargin=1.5em,itemsep=2pt,topsep=2pt]
\item \textbf{Python Code Generation Rate (Figure~\ref{fig:four_u}A).} Measures the proportion of responses containing a Python fenced code block across all three dynamic seeds and the uniform control.
\item \textbf{Simulated Execution Rate (Figure~\ref{fig:four_u}B).} Applies a stricter criterion requiring a closed Python code block immediately followed by non-empty model-simulated output. Starting from 37.98\% at M0, this rate peaks at 78.65\%--83.50\% at R5--R6 and retreats by 20.05--26.06\pp\ to 55.05\%--62.89\% at R15 across all four runs, indicating that full simulated execution recedes alongside code generation.
\item \textbf{Global Execution Benefit (Figure~\ref{fig:four_u}C).} Across 46 distinct checkpoints, including the shared R0 baseline and 45 post-training checkpoints spanning R1--R15 across all three dynamic seeds, we intercept the model's first native Python block on the exact same prefix and replace simulated output with real Python execution, measuring net accuracy gain over all 5,292 items. Global execution benefit rises from $+2.49$\pp\ at R0 to a three-seed mean peak of $+7.80 \pm 0.11$\pp\ at R4, with individual seed peaks of $+7.86$, $+7.88$, and $+7.94$\pp\ at R4--R5. It then declines back to $+2.46 \pm 0.41$\pp\ at R15, nearly returning to the base-model baseline despite minor single-generation fluctuations.
\item \textbf{Conditional Execution Benefit (Figure~\ref{fig:four_u}D).} Because global benefit approximates trigger frequency times conditional benefit, global decline alone could stem merely from writing less code. Restricting evaluation to naturally triggered items separates conditional utility from aggregate trigger volume. The naturally triggered subset can change across generations; the conditional curve therefore measures execution benefit on the problems selected for code generation by each evolving policy, rather than on a fixed cross-generation subset. Conditional execution benefit peaks even earlier at R3 across all three seeds, reaching $+10.72$, $+10.36$, and $+9.92$\pp\ for a mean of $+10.33 \pm 0.40$\pp, before falling to $+5.11$, $+3.49$, and $+4.06$\pp\ at R15 over 2,914, 3,041, and 3,329 triggered problems.
\end{enumerate}

These four indicators are correlated views of one behavioral phenomenon rather than four statistically independent tests. Together, they reveal a consistent phase ordering: conditional execution utility peaks first at R3, global execution utility peaks next at R4--R5, strategy usage frequency peaks slightly later at R5--R6, and all four recede together as direct reasoning matures. As supporting context outside these four core curves, Seed~1's code-conditioned accuracy gap between responses with and without Python code moves from $+14.58$\pp\ at R0 to $+22.25$\pp\ at R5 and narrows back to $+14.69$\pp\ at R15 as non-code accuracy climbs from 25.21\% at M0 to 53.06\%--61.96\% at R15 across all four text-only lineages. Analogous to instructional scaffolding \cite{wood1976scaffolding}, programmatic reasoning acts as a temporary behavioral support that expands early and recedes as unaided reasoning strengthens, here without an external tutor.

\subsection{Fixed-Item Strategy Paths and Reward-Assignment Control}
\label{sec:c2_paths_shuffle}

Aggregate curves could still mask opposite movements across different subsets of problems. To examine item-level dynamics, we stratify all 5,292 Unified Audit items post hoc by binary Python code generation status $(c_{\text{R0}}, c_{\text{R5}}, c_{\text{R15}}) \in \{0,1\}^3$ across three discrete observation checkpoints: R0, R5, and R15 (Figure~\ref{fig:paths_shuffle}A; complete eight-path tables appear in Appendix~\ref{app:strategy}). Three cohorts summarize the main behavioral patterns across all three dynamic seeds and Uniform:
\begin{itemize}[leftmargin=1.4em,itemsep=2pt,topsep=2pt]
\item \textbf{No code at observed checkpoints (\texttt{000}).} Items generating no Python code block at R0, R5, or R15 improve substantially across these checkpoints. In Seed~1 (318 items), accuracy climbs from 14.47\% at R0 to 48.43\% at R5 and 65.72\% at R15, reflecting 165 wrong-to-right flips against 2 right-to-wrong flips; across all four lineages, terminal accuracy reaches 52.88\%--68.21\%.
\item \textbf{Adopt then drop (\texttt{010}).} Items with no Python code at R0, Python code at R5, and no Python code at R15 continue gaining accuracy after dropping code. In Seed~1 (854 items), accuracy rises from 18.50\% at R0 to 61.12\% at R5 and 69.09\% at R15; across all four lineages (648--926 items), R15 accuracy reaches 65.28\%--70.12\%, exceeding R5 in every run.
\item \textbf{Adopt and retain (\texttt{011}).} The largest cohort in every lineage (1,660--2,135 items) generates no Python code at R0 and retains Python code at both R5 and R15, attaining consistently high terminal accuracy at 77.71\%--79.61\%. The large \texttt{011} cohort retains high terminal accuracy despite the aggregate decline in code generation, indicating differentiated strategy usage across items rather than uniform abandonment of programmatic reasoning.
\end{itemize}
Because these cohorts condition on realized behavior at three discrete checkpoints, they describe observed strategy shifts and accompanying capability growth rather than proving causal internalization of code into latent weights, nor do they rule out transient code generation at intermediate unobserved generations for \texttt{000} items. Qualitative inspection in Appendix~\ref{app:cases}, Case~H.4, illustrates one concrete \texttt{010} transition: without an interpreter, R5 writes valid Python syntax whose simulated output is hallucinated, whereas R15 omits code simulation and solves accurately by explicit arithmetic derivation.

\fig{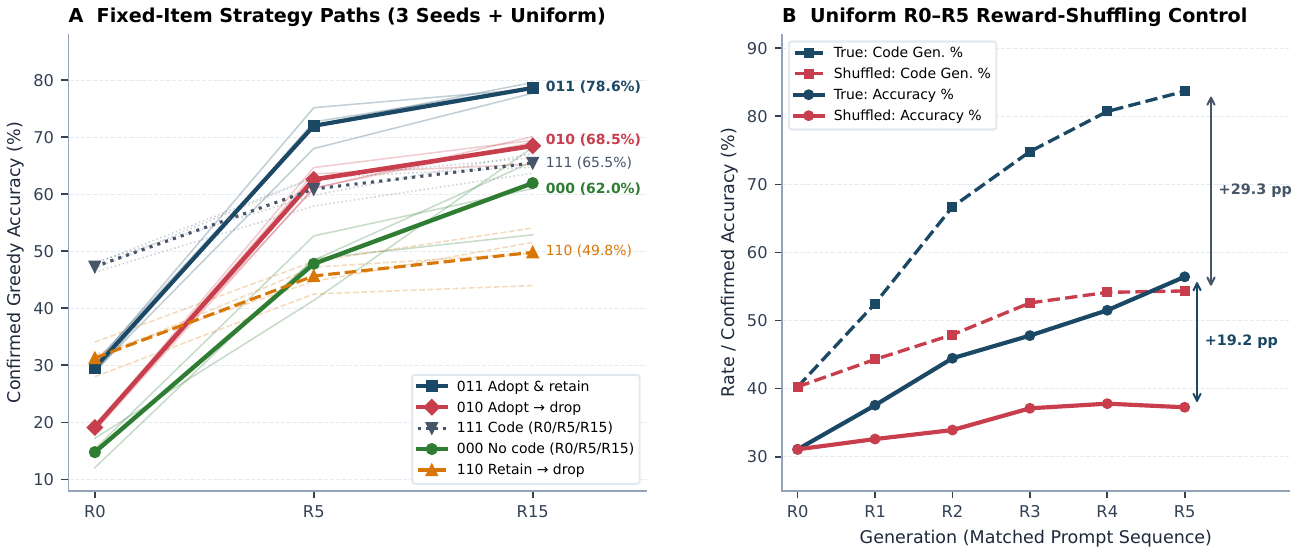}{0.99}{\label{fig:paths_shuffle}\textbf{Fixed-item strategy paths and response-level reward control.} \textbf{A}: Post-hoc accuracy across three discrete checkpoints (R0, R5, R15) for three dynamic seeds and Uniform, where faint lines show individual runs and bold lines show four-run means. Both \texttt{000} and \texttt{010} improve substantially while \texttt{011} retains strong programmatic accuracy. \textbf{B}: Matched Uniform R0--R5 control over 625 updates on an identical prompt sequence comparing true binary and within-group shuffled rewards. Faithful rewards open $+19.16$\pp\ accuracy and $+29.33$\pp\ Python code generation leads by R5 despite a 0.065\% active clipping rate.}

Finally, because Shao et al.\ \cite{shao2026spurious} showed that even spurious rewards can amplify code priors on \texttt{Qwen2.5-Math}, we evaluate our matched R0--R5 within-group reward-shuffling control on the exact prompt sequence of the uniform arm (Figure~\ref{fig:paths_shuffle}B and Appendix~\ref{app:strategy}). Holding centered within-group reward correlation near zero at $-0.0036$ in R5 still produces modest behavioral drift. By R5, the shuffled arm adds 327 confirmed answers, rising 6.18\pp\ to 37.26\%, lifts Python code generation from 40.27\% to 54.35\%, and lowers exact entropy modestly from 0.4236 to 0.3471\,nats, even though token-weighted active clipping remains very low at 0.065\% compared with 0.052\% under true rewards. Preserving faithful response-level correctness, however, accounts for the dominant share of improvement in every generation. By R5, the true-reward arm reaches 2,986/5,292 (56.42\%) and 83.67\% Python code generation, opening a $+19.16$\pp\ lead (1,014 additional confirmed answers) and a $+29.33$\pp\ code-generation lead over the shuffled arm. Because both arms generate on-policy rollouts from diverging policies after step~1, this control does not isolate the exact mechanism behind the residual drift, yet it provides strong evidence that response-level correctness feedback plays a primary role in early capability growth and programmatic amplification. Across covered fixed entropy panels, dynamic Text-RSI Seeds~1 and~2 contract from 0.4236 to 0.1224 and 0.1693\,nats by R15, while Seed~3 Text-RSI and Uniform lack fixed-panel exact entropy for R1--R15 and are left blank in Appendix~\ref{app:strategy}.

\section{Environmental Feedback and Stability Limits}
\label{sec:c3}

At generation~5 of the original Seed~1 experiment, while programmatic reasoning was surging toward 85\%--90\% and before the Text-R15 endpoint was available, we asked how providing a real Python interpreter during training would reshape subsequent strategy evolution, generalization trade-offs, and long-horizon stability.

\subsection{Environment-Induced Strategy Divergence}
\label{sec:c3_fork}

Forking verified identical step-625 checkpoints into text-only versus live-execution training immediately splits policy behavior across all three seeds (Figure~\ref{fig:c3_fork}A). Whereas Text-RSI retreats steadily from 85\%--90\% down to 59.5\%--70.4\% Python code generation by R15, Online TIR maintains high tool invocation across generations R6--R15: 81.22\%--88.36\% in Seed~1, 85.05\%--90.27\% in Seed~2, and 84.05\%--94.33\% in Seed~3, while sustaining 92.1\%--94.0\% clean execution success and 68.8\%--77.9\% runtime-error repair (Appendix~\ref{app:fork}). Rather than withdrawing programmatic reasoning, real execution feedback reinforces and stabilizes tool invocation throughout the normal training horizon.

This environmental split parallels the sharp behavioral contrast seen in official reference evaluations on the 14,810-problem external Full suite (Figure~\ref{fig:c3_fork}A, right strip). Official \texttt{Instruct-CoT} generates a Python code block on only 8 of 14,810 problems (0.05\%), with zero simulated outputs and zero tool invocations. By contrast, official \texttt{Instruct-TIR} logs tool invocations on 13,838 of 14,810 problems (93.44\%). Both evaluations query the same official \texttt{Qwen2.5-Math-1.5B-Instruct} checkpoint under different native inference modes and prompt templates rather than separate training runs, so they serve as descriptive behavioral anchors rather than a controlled training ablation. Our shared R5 fork supplies the controlled counterpart showing how environmental feedback steers an identical checkpoint along diverging behavioral paths.

\fig{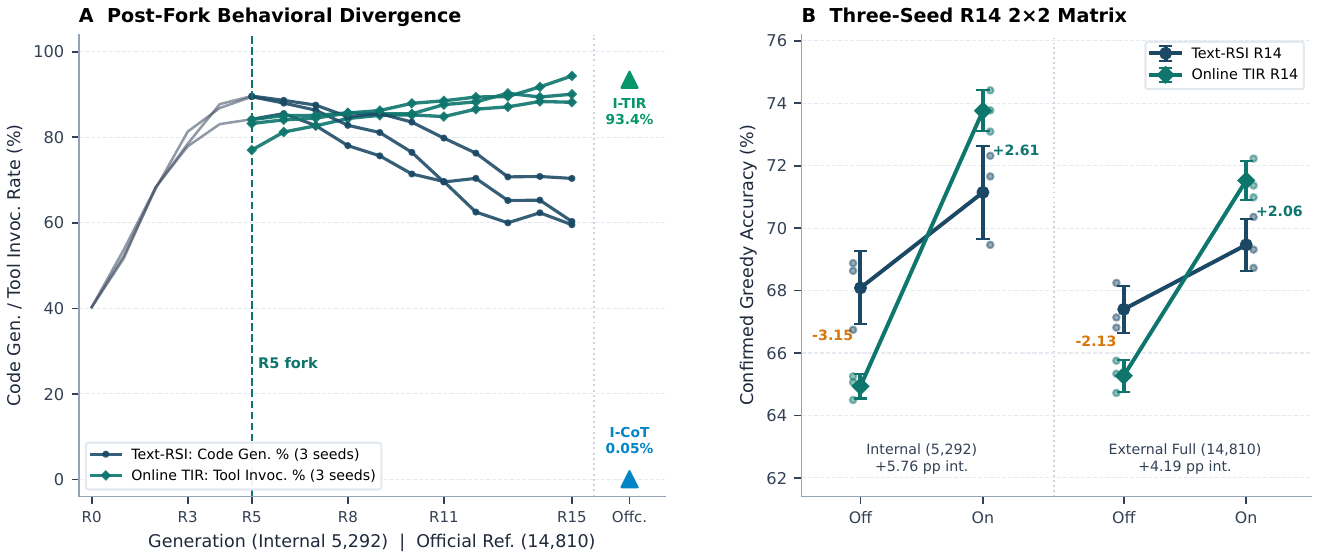}{1.00}{\label{fig:c3_fork}\textbf{Post-fork behavioral divergence and the three-seed R14 2$\times$2 comparison.} \textbf{A}: Across three seeds forked at step~625, Text-RSI retreats to 60\%--70\% Python code generation over R6--R15 while Online TIR sustains 81\%--94\% tool invocation, paralleling the same official \texttt{Qwen2.5-Math-1.5B-Instruct} checkpoint evaluated in native CoT (0.05\% code generation) versus TIR mode (93.4\% tool invocation). \textbf{B}: Three-seed R14 confirmed accuracy (mean $\pm$ sample SD with individual seed markers) on Unified Audit ($n=5{,}292$) and External Full ($n=14{,}810$), illustrating Tool-Off trade-offs ($-3.15$ and $-2.13$\pp), Tool-On gains over Zero-shot TIR ($+2.61$ and $+2.06$\pp), and positive mode interactions ($+5.76$ and $+4.19$\pp).}

\subsection{Tool-Enhanced Reasoning and Standalone Trade-Offs}
\label{sec:c3_matrix}

Evaluating both training branches at the common R14 checkpoint with tools disabled and enabled compares our four configured training-and-inference modes. All four cells share the raw prompt format (\texttt{Question:\ \{problem\}\textbackslash nAnswer:}), stop rules, and the 3,000-token inference budget within the 4,096-token context limit, while differing in trained weights (Text-RSI versus Online TIR) and whether the multi-turn Python sandbox (up to four execution turns under the same native Python-to-output boundary parser) is disabled (Native Text, Tool-Off) or enabled (Zero-shot TIR, Tool-On). In the two tool-enabled cells, Online TIR Tool-On executes live multi-turn decoding from scratch, whereas Zero-shot TIR branches from the archived Native Text first-pass output at its first complete Python-to-output boundary (retaining non-triggering trajectories verbatim) and continues interactively for up to four total turns. Table~\ref{tab:r14-2x2} and Figure~\ref{fig:c3_fork}B report the three-seed 2$\times$2 comparison and within-seed paired contrasts across internal, external greedy, overlap-controlled, and competition suites.

Four directional patterns replicate across all three seeds on the aggregate internal, external greedy, overlap-controlled, and competition Avg@32 views, with occasional single-seed variance on smaller individual benchmarks and competition Pass@32:
\begin{enumerate}[leftmargin=1.5em,itemsep=2pt,topsep=2pt]
\item \textbf{Immediate Zero-shot TIR access.} Plugging a live Python interpreter into Text-RSI R14 weights without any tool training adds $+3.06 \pm 0.36$\pp\ on Unified Audit, $+2.07 \pm 0.14$\pp\ on External Full (67.40\% to 69.46\%), $+2.41 \pm 0.73$\pp\ on competition Avg@32, and $+5.90 \pm 2.22$\pp\ on competition Pass@32.
\item \textbf{Additional gain from Online TIR training.} Training with live execution adds a further $+2.61 \pm 1.09$\pp\ internally and $+2.06 \pm 0.51$\pp\ on External Full (69.46\% to 71.53\%), lifting competition Avg@32 by $+3.45 \pm 0.74$\pp\ to 26.98\%. On competition Pass@32, the mean contrast is $+2.05 \pm 3.11$\pp, with Online TIR Tool-On exceeding Zero-shot TIR in two of three seeds.
\item \textbf{Standalone Tool-Off trade-off.} Online tool training carries a reproducible standalone cost. Disabling Python at those exact R14 weights drops accuracy below Text-RSI Native Text siblings by $-3.15 \pm 0.78$\pp\ internally (64.93\% versus 68.08\%) and by $-2.13 \pm 0.56$\pp\ on External Full (65.27\% versus 67.40\%). This trade-off persists on Dedup 8,631 at $-2.57 \pm 0.16$\pp. Online TIR Tool-Off still retains higher tool-free external accuracy (65.27\%) than official \texttt{Instruct-TIR Tool-Off} (60.03\%), although isolating prefix effects from other training differences would require a direct M0-to-TIR control.
\needspace{4\baselineskip}
\item \textbf{Positive training-by-inference interaction.} Within-weight tool dependence widens from $+2.07$\pp\ in Text-RSI to $+6.26 \pm 0.22$\pp\ in Online TIR on External Full. That shift yields a replicated positive interaction of $+4.19 \pm 0.15$\pp\ externally, $+5.76 \pm 0.63$\pp\ internally, $+4.47 \pm 0.38$\pp\ on competition Avg@32, and $+5.38 \pm 1.33$\pp\ on competition Pass@32.
\end{enumerate}
The interaction contrasts the four configured training-and-inference modes and should not be interpreted as the same-prefix execution intervention in Figure~\ref{fig:four_u}. Because on-policy rollouts and dynamic problem selections also diverge between Text-RSI and Online TIR after generation~6, with R7 family overlap narrowing to 821--854 of 2,000 families, cross-branch contrasts capture the joint effect of execution feedback, subsequent training trajectories, and learned weights.

\begin{table}[htbp]
\centering
\caption{\textbf{Three-seed R14 2$\times$2 training-by-inference comparison and within-seed paired contrasts.} Panel~A reports confirmed accuracy (Mean $\pm$ Sample SD across Seeds~1--3) across the four configured training-and-inference modes. Panel~B computes each paired contrast within each seed before averaging across the three seeds. Contrasts reflect configured mode differences and joint post-fork training trajectories rather than the same-prefix intervention in Figure~\ref{fig:four_u}; adjudication bounds remain narrow across all cells (Appendix~\ref{app:external}).}
\label{tab:r14-2x2}
\small
\begingroup\setlength{\tabcolsep}{4.0pt}\resizebox{\linewidth}{!}{\begin{tabular}{@{}lccccc@{}}
\toprule
Configuration / Paired Contrast & Unified Audit & External Full & Dedup 8,631 & Comp.\ Avg@32 & Comp.\ Pass@32 \\
 & ($n=5{,}292$) & ($n=14{,}810$) & ($n=8{,}631$) & ($4{,}160$ draws) & ($130$ probs) \\
\midrule
\multicolumn{6}{@{}l}{\textit{Panel A: Four-cell R14 confirmed accuracy (Mean $\pm$ Sample SD across 3 seeds, \%)}} \\
Text-RSI Native Text & 68.08 $\pm$ 1.17 & 67.40 $\pm$ 0.75 & 68.64 $\pm$ 0.29 & 21.12 $\pm$ 0.41 & 55.38 $\pm$ 3.08 \\
Text-RSI Zero-shot TIR & 71.15 $\pm$ 1.49 & 69.46 $\pm$ 0.83 & 70.45 $\pm$ 0.40 & 23.53 $\pm$ 1.14 & 61.28 $\pm$ 1.60 \\
Online TIR Tool-Off & 64.93 $\pm$ 0.39 & 65.27 $\pm$ 0.52 & 66.07 $\pm$ 0.40 & 20.10 $\pm$ 0.06 & 52.05 $\pm$ 2.35 \\
Online TIR Tool-On & 73.76 $\pm$ 0.66 & 71.53 $\pm$ 0.64 & 71.97 $\pm$ 0.52 & 26.98 $\pm$ 0.48 & 63.33 $\pm$ 1.60 \\
\midrule
\multicolumn{6}{@{}l}{\textit{Panel B: Within-seed paired contrasts and interaction (Mean $\pm$ Sample SD, pp)}} \\
Text-RSI Native Text $-$ M0 & $+37.00$ $\pm$ 1.17 & $+23.80$ $\pm$ 0.75 & $+23.66$ $\pm$ 0.29 & $+16.77$ $\pm$ 0.41 & $+20.00$ $\pm$ 3.08 \\
Zero-shot TIR $-$ Native Text & $+3.06$ $\pm$ 0.36 & $+2.07$ $\pm$ 0.14 & $+1.81$ $\pm$ 0.13 & $+2.41$ $\pm$ 0.73 & $+5.90$ $\pm$ 2.22 \\
Online TIR Tool-On $-$ Zero-shot TIR & $+2.61$ $\pm$ 1.09 & $+2.06$ $\pm$ 0.51 & $+1.53$ $\pm$ 0.13 & $+3.45$ $\pm$ 0.74 & $+2.05$ $\pm$ 3.11 \\
Online TIR Tool-Off $-$ Native Text & $-3.15$ $\pm$ 0.78 & $-2.13$ $\pm$ 0.56 & $-2.57$ $\pm$ 0.16 & $-1.03$ $\pm$ 0.47 & $-3.33$ $\pm$ 4.44 \\
Online TIR Tool-On $-$ Tool-Off & $+8.82$ $\pm$ 0.46 & $+6.26$ $\pm$ 0.22 & $+5.91$ $\pm$ 0.26 & $+6.88$ $\pm$ 0.55 & $+11.28$ $\pm$ 1.94 \\
\textbf{Interaction: (On$-$Off)$-$(Zero$-$Text)} & \textbf{$+5.76$ $\pm$ 0.63} & \textbf{$+4.19$ $\pm$ 0.15} & \textbf{$+4.09$ $\pm$ 0.13} & \textbf{$+4.47$ $\pm$ 0.38} & \textbf{$+5.38$ $\pm$ 1.33} \\
\bottomrule
\end{tabular}
}\endgroup
\end{table}

\FloatBarrier
\subsection{Late-Stage Stability Limits}
\label{sec:c3_r17}

If minimalist outcome-only self-improvement sustains fifteen generations without manual intervention, can it run indefinitely? To probe the boundary beyond peak performance, we extended Seed~1 Online TIR past its R14--R16 plateau to generation~17. Between R16 and R17, the policy exhibits a mirror image of Text-RSI's late-stage retreat (Figure~\ref{fig:mirror}A--B). Tool invocation rises by 305 problems, climbing from 4,720/5,292 (89.19\%) to 5,025/5,292 (94.95\%). Over the same update generation, confirmed accuracy drops sharply in \emph{both} modes. Tool-On falls by 284 problems, from 3,865 (73.03\%) to 3,581 (67.67\%), reflecting 542 right-to-wrong transitions, 259 wrong-to-right transitions, and 1 right-to-unresolved transition (alongside 1 unresolved-to-wrong and 1 unresolved-to-unresolved item). Tool-Off falls simultaneously by 304 problems, from 3,419 (64.61\%) to 3,115 (58.86\%), reflecting 596 right-to-wrong transitions, 293 wrong-to-right transitions, and 1 right-to-unresolved transition.

Four fixed-opportunity diagnostics indicate that this degradation reflects reasoning and execution breakdown rather than verifier artifacts or simple repetition loops (Figure~\ref{fig:mirror}C and Appendix~\ref{app:fork}):
\begin{itemize}[leftmargin=1.4em,itemsep=2pt,topsep=2pt]
\item \textbf{Shared tool-calling problems.} Among the 4,582 items invoking Python in both R16 and R17, confirmed accuracy falls from 3,460 (75.51\%) to 3,238 (70.67\%), accounting for 78.2\% of the net Tool-On loss.
\item \textbf{Runtime reliability and error repair.} Overall execution success drops from 4,827/5,169 (93.38\%) to 5,130/5,660 (90.64\%), as raw runtime errors climb from 302 to 479. On the 110 problems where both generations encounter a visible runtime error (matching intermediate event class rather than identical code), successful code revision falls from 72 (65.45\%) to 58 (52.73\%).
\item \textbf{Exact-scalar commitment.} On the 1,485 problems where both generations receive a final executed scalar matching the integer Gold answer, correct final submission drops from 1,456 (98.05\%) to 1,415 (95.29\%). Qualitative traces in Appendix~\ref{app:cases} show both failure directions: on \texttt{unified:04a2738f}, both checkpoints receive \texttt{9.0} from Python, yet R16 submits 9 while R17 submits 12; conversely, on \texttt{unified:0ce963ce}, both receive $-588$, while R17 corrects R16's $-120$.
\item \textbf{Verifier-independent integer check and entropy rebound.} On 2,325 problems with explicit terminal integers checked independently of the rule-based verifier, exact equality drops from 1,991 (85.63\%) to 1,874 (80.60\%). Identical code repetition \emph{decreases} from 46 to 36 while budget terminations rise from 99 to 137, and exact full-vocabulary token entropy \emph{rebounds} sharply from 0.1599 to 0.2587\,nats in Tool-On and from 0.1557 to 0.2396\,nats in Tool-Off.
\end{itemize}

\fig{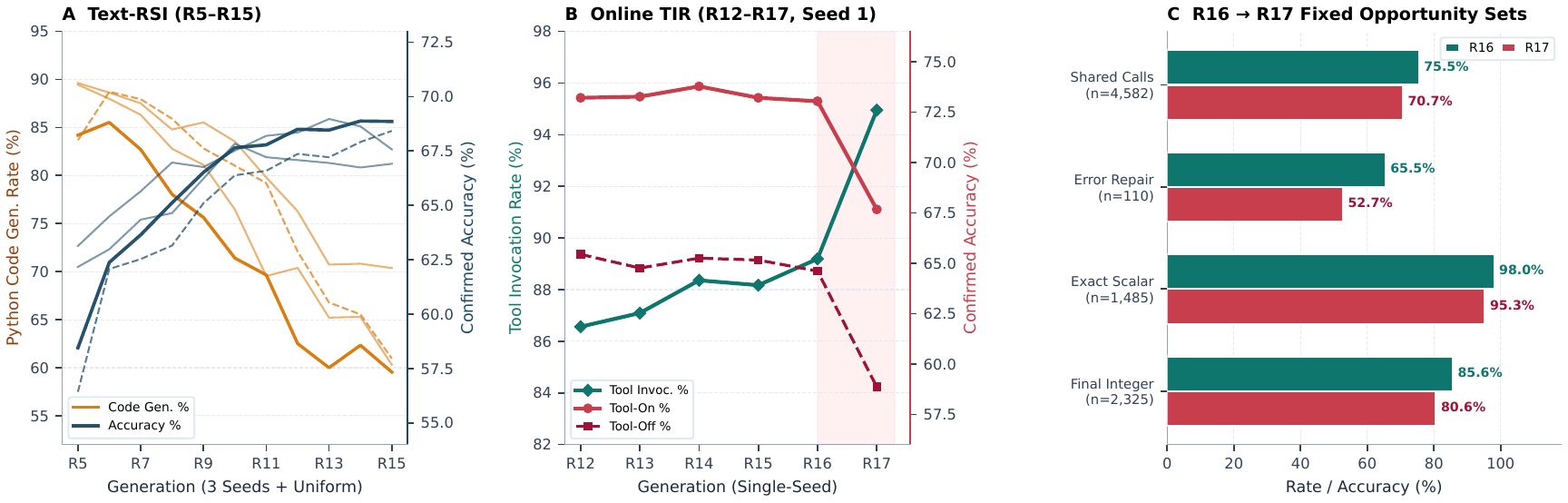}{1.00}{\label{fig:mirror}\textbf{Mirror decoupling of strategy frequency and accuracy, and R16$\to$R17 diagnostics.} \textbf{A}: Across late-horizon Text-RSI (R5--R15, three dynamic seeds and dashed Uniform with Seed~1 in bold), Python code generation rate falls 19.3--29.2\pp\ while confirmed accuracy rises 4.4--6.5\pp. \textbf{B}: In the single-seed Seed~1 Online TIR extension (R12--R17), tool invocation surges to 94.95\% (+305 items) while Tool-On ($-284$) and Tool-Off ($-304$) accuracy fall sharply and exact entropy rebounds from 0.160 to 0.259\,nats. \textbf{C}: R16$\to$R17 accuracy declines across four non-additive fixed opportunity sets, alongside rising budget terminations (99 to 137) and declining verbatim code repeats (46 to 36).}

Because R17 is a single-seed extension, it documents an empirical late-stage stability boundary rather than asserting that every prolonged RL run must collapse, nor does it establish rising tool invocation as the sole cause of degradation. Placed beside Text-RSI's autonomous strategy retreat, however, it completes a mirror pair: declining strategy utilization can accompany rising capability, and rising strategy utilization can accompany degrading capability. Neither frequency of Python code generation nor frequency of tool invocation can be treated as a monotonic proxy for reasoning quality.

\section{Related Work}
\label{sec:related}

We organize prior literature along the same progression as our study: design complexity in iterative self-training and base-model RLVR, training and inference compute complexity, behavioral priors and entropy dynamics, and tool-integrated reasoning stability.

\paragraph{Iterative self-training and base-model RLVR.}
Bootstrapping language model policies from their own rollouts draws on both iterative supervised self-training with verifiable answers, such as STaR \cite{zelikman2022star} and $\text{ReST}^{\text{EM}}$ \cite{singh2024restem}, and growing-batch offline reinforcement learning such as ReST \cite{gulcehre2023rest}, which alternates trajectory generation with reward-filtered offline policy updates and was originally evaluated on machine translation. Recent extensions add adaptive problem selection via non-stationary multi-armed bandits in SEC \cite{chen2025sec}, self-proposed coding tasks via self-play in Absolute Zero \cite{zhao2025az}, or exit-based sampling and diversity scoring to curb overthinking in HSIR \cite{zhong2026hsir}. In parallel, DeepSeekMath \cite{shao2024deepseekmath} introduced GRPO and DeepSeek-R1 \cite{deepseek2025r1} catalyzed outcome-only RLVR directly from base models, followed by analyses of unbiased optimization in Dr.\ GRPO and \texttt{Oat-Zero-1.5B} \cite{liu2025drgrpo}, base-model Zero-RL in SimpleRL-Zoo \cite{zeng2025simplerl}, and multi-component large-scale stabilization in DAPO \cite{yu2025dapo}. Our ScafRSI-to-MinRSI progression bridges these two lineages directly from one shared base model and corpus, showing that removing multi-action supervised selection and adaptive curricula still supports fifteen continuous generations of on-policy improvement.

\paragraph{Training and inference compute complexity.}
Low-rank adaptation \cite{hu2022lora} has been shown to match full-parameter RL across all-layer attention and MLP placements \cite{schulman2025lora}, enabling low-cost LoRA RLVR from distilled checkpoints in Tina \cite{wang2026tina} and memory-compressed single-GPU 7B training in PocketRL \cite{chung2026pocketrl}. At the opposite compute scale, DeepScaleR \cite{luo2025deepscalerblog,luo2025eecs} scales 1.5B RL across staged 8K--24K context windows over 3,800 A100-80GB GPU-hours, while ProRL \cite{liu2025prorl} sustains prolonged RL using KL regularization and periodic reference-policy resets. These prolonged studies engage an active debate over whether RL expands reasoning support beyond base coverage \cite{yue2025incentivize,wu2025leash}. Concurrently, efficient-reasoning studies document overthinking in long-CoT models \cite{chen2025overthinking} and introduce explicit length penalties or budget controls to curb token usage \cite{arora2025efficient,aggarwal2025l1}. Our results complement both lines: starting directly from an undistilled base model with rank-32 LoRA and zero KL or length penalties, MinRSI shortens responses while improving finite-budget accuracy and token efficiency.

\paragraph{Behavioral priors, autonomous scaffolding, and entropy dynamics.}
Classic developmental psychology defined scaffolding as temporary support withdrawn as independent competence grows \cite{wood1976scaffolding}. In language models, offloading arithmetic to Python was pioneered by PAL \cite{gao2023pal} and Program of Thoughts \cite{chen2023pot}. Recent RLVR studies show that pretraining cognitive priors govern whether base models self-improve \cite{gandhi2025cognitive}, that even single-example RLVR can trigger rapid gains \cite{wang2025one}, and that spurious or random rewards can push \texttt{Qwen2.5-Math}'s simulated code rate above 90\% in short runs \cite{shao2026spurious}. Simultaneously, entropy analyses characterize entropy collapse via policy-gradient covariance \cite{cui2026entropy}, identify high-entropy minority forking tokens as key exploration drivers \cite{wang2025entropy8020}, and propose explicit entropy interventions \cite{cheng2025exploration,hao2026entropy}. Extending observation from five to fifteen generations captures longitudinal behavior that short runs miss: after initial prior amplification, four complementary strategy-frequency and execution-utility indicators trace reproducible inverted-U curves with ordered peaks under faithful rewards, while passive full-vocabulary entropy tracking captures both ScafRSI's sharp contraction and R17's destabilizing entropy rebound.

\paragraph{Tool-integrated reasoning and stability boundaries.}
Supervised tool-integrated reasoning was established by ToRA \cite{gou2024tora} and extended with hint-based self-training in START \cite{li2025start}. End-to-end tool RL systems include ReTool with SFT cold-start \cite{feng2025retool}, base-initialized ToRL \cite{li2025torl}, and adaptive tool selection in AutoTIR \cite{wei2025autotir}. ZeroTIR \cite{mai2025zerotir} reports an overall positive association between code use and accuracy, while code use itself varies non-monotonically during training. More recently, SimpleTIR \cite{xue2025simpletir} diagnoses multi-turn TIR collapse via void turns and gradient spikes, while Zeng et al.\ \cite{zeng2026tooloveruse} analyze outcome-reward-driven tool overuse and its trade-off with internal knowledge. Our shared R5 fork quantifies this Tool-Off trade-off across three seeds, and our Seed~1 R17 extension complements SimpleTIR by exposing a late-stage failure mode where tool invocation surges while verbatim code repetition falls, exact entropy rebounds, and execution-to-answer commitment weakens.

\section{Discussion, Limitations, and Conclusion}
\label{sec:discussion}

Stepping back from individual benchmarks, our longitudinal study challenges an implicit assumption in contemporary reasoning research: that stronger reasoning almost always requires adding more pipeline stages, more training compute, more frequent tool invocation, or longer test-time chains of thought. Across our controlled experiments on a fixed 1.5B base model and mathematics corpus, five empirical observations emerge:
\begin{quote}
\emph{Less external scaffolding can still support learning.}\\
\emph{Less training compute can reach comparable capability.}\\
\emph{Less strategy utilization can accompany better reasoning.}\\
\emph{Less inference compute can deliver more correct answers.}\\
\emph{More training does not always yield more improvement.}
\end{quote}

These five observations do not share a single hidden mechanism, nor do they imply that heavy scaffolds, long chains of thought, or live tool environments lack value. Rather, they point to three practical lessons for evaluating and deploying self-improving reasoners. First, endpoint benchmark tables evaluated at generous token budgets obscure finite-budget delivery; models trained without length shaping can attain competitive accuracy while keeping responses concise and budget terminations rare. Second, prescribing a fixed reasoning template may restrict opportunities for autonomous strategy adaptation, whereas leaving strategy selection open allows programmatic reasoning to expand and recede alongside unaided competence. Third, monitoring only accuracy or strategy frequency is insufficient for prolonged RL loops. Because Text-RSI gains accuracy while reducing Python code generation and Online TIR loses accuracy at R17 while increasing tool invocation, practitioners should track joint strategy trajectories, execution-to-commitment consistency, and policy entropy alongside validation accuracy to detect emerging instability early.

\paragraph{Limitations and scope boundaries.}
Several boundaries qualify our conclusions. All primary 1.5B lineages initialize from a single pretrained family, \texttt{Qwen2.5-Math-1.5B}, whose strong mathematical and programmatic priors enable zero-SFT learning; extrapolating to other base families or larger parameter scales remains open. Mathematical specialization does not guarantee complete preservation of non-target capabilities. Our cross-domain evaluations identify consistent declines on ARC-Challenge and modest increases in language-modeling perplexity, with larger average degradation in the Online TIR branch (Appendix~\ref{app:retention}). Cross-system compute comparisons report native device-hours across distinct GPUs, specifically RTX 4090 for ScafRSI, A100-40GB for MinRSI, and A100-80GB for DeepScaleR, rather than equal-FLOPs or wall-clock user latency experiments. Our external mathematical comparisons apply strictly to the shared 3,000-token inference budget rather than 16K--32K long-CoT regimes. While core Text-RSI and Online TIR results replicate across three independent seeds on aggregate views, the Uniform curriculum, within-group reward shuffling, and R17 extension are single-lineage controls whose findings document existence rather than universal laws. Independent auditing also identified 19 source families in \texttt{NuminaMath-1.5} whose prompts contain answer text, appearing in 44 of 90,000 dynamic Text-RSI slots, and 30 fixed entropy panels remain unmeasured for Seed~3 Text-RSI and Uniform (Appendices~\ref{app:corpus} and~\ref{app:strategy}). Finally, post-hoc fixed-item paths document behavioral reorganization across three discrete checkpoints without isolating internal weight-level mechanisms, which we leave to dedicated mechanistic investigation.

\paragraph{Conclusion.}
Starting from a raw 1.5B base model under binary outcome supervision, this study shows that sustained mathematical self-improvement can accompany reductions in design, training-compute, and inference-compute complexity, while revealing autonomous strategy reorganization in text-only learning, tool-use trade-offs under live execution, and a late-stage stability boundary. Recognizing both the viability of minimalist training and the non-monotonic relationship between strategy utilization and reasoning capability offers a grounded basis for building more efficient, transparent, and stable self-improving systems. The most profound principles are often the simplest.

\section*{AI Disclosure Statement}
Generative AI tools were used to assist with code development, experimental analysis, and manuscript preparation. The authors reviewed and verified the AI-assisted outputs and take full responsibility for the scientific claims, methodology, reported results, and all content of this work.

\vspace{6pt}
\bibliographystyle{unsrtnat}
\bibliography{references}

\FloatBarrier
\clearpage
\appendix
\appendixcontents

\appsec{ScafRSI Four-Action Protocol, Learning Curves, and M22-Init Pilot}{app:scaf}

ScafRSI evaluates whether structured supervised self-training can sustain multi-generation mathematical improvement without collapsing. Three independent lineages with root seeds \texttt{20261106}, \texttt{1729043957}, and \texttt{1924270601} initialize from the shared \texttt{Qwen2.5-Math-1.5B} Base and run over twenty-two generations, M1--M22, on the identical 25,576-family \texttt{NuminaMath-1.5} corpus.

\apppara{Four-action competition and greedy selection}
At every generation, the active parent model generates two sampled solutions ($T=0.7$, top-$p=0.95$, max 2,048 tokens) for each of 12,000 candidate families determined by seed and generation. Four candidate training sets of 2,000 families each are constructed from admissible complete solutions:
\begin{itemize}[leftmargin=1.4em,itemsep=2pt,topsep=2pt]
\item \textbf{Action A (\texttt{self\_uniform}):} 2,000 fresh families with at least one correct self-generated draw, selecting one verified self-answer per family by fixed draw-ID hash.
\item \textbf{Action B (\texttt{self\_boundary}):} 2,000 fresh families with exactly one correct draw out of two, targeting boundary difficulty using verified self-answers.
\item \textbf{Action C (\texttt{ref\_failure}):} 2,000 fresh families where both draws fail, training on the original reference solution.
\item \textbf{Action D (\texttt{mixed\_replay}):} At M1, 1,000 verified self-answers plus 1,000 failed reference solutions. From M2 onward, 1,000 verified self-answers, 500 failed reference solutions, and 500 unchanged replays from earlier winning targets excluding families already selected in the current action.
\end{itemize}
Each feasible candidate trains for one epoch of 63 AdamW updates from the same merged BF16 parent weights, with a freshly initialized LoRA adapter (zero-initialized $B$ matrices) and optimizer for each candidate; after fitting, each candidate's LoRA delta is merged in FP32 and exported in BF16. Candidates are ranked greedily by integer confirmed correct count on a fixed 481-problem validation set with deterministic tie-breaking order A, B, C, D. Negative-gain winners are permitted so selection never stalls. Two of the 264 total candidate slots, one each in Seeds~2 and~3, lacked sufficient supply and were omitted rather than zero-filled, leaving 262 realized candidate fits and 66 sequential winners. Table~\ref{tab:app-scaf} summarizes per-seed winner counts, native 2,048-token ShadowAudit ($n=3{,}967$) progress, maximum peak-to-trough drawdowns, and exact full-vocabulary Shannon entropy.

\begin{table}[htbp]
\centering
\caption{\textbf{ScafRSI three-seed summary across M0--M22.} Native ShadowAudit ($n=3{,}967$) uses the historical 2,048-token protocol (M0 baseline 1,193/3,967, or 30.07\%) and never participates in action selection. Exact $H$ measures token-weighted full-vocabulary Shannon entropy (nats) on the shared $128\times 8$ diagnostic panel ($T=1$, top-$p=1$).}
\label{tab:app-scaf}
\small
\begingroup\setlength{\tabcolsep}{3.0pt}\resizebox{\linewidth}{!}{\begin{tabular}{@{}lrrrrrrrrr@{}}
\toprule
Seed & Realized & Winners & Native Shadow & M1--M11 & M12--M22 & Max Peak & Exact $H$ & Exact $H$ & Exact $H$ \\
 & Fits & (A/B/C/D) & M22 (/3,967) & Gain (pp) & Gain (pp) & Drawdown & M0 & M1 & M22 \\
\midrule
Seed 1 (20261106) & 88/88 & 7/11/0/4 & 57.17\% (2,268) & +21.00 & +6.10 & 1.97\pp & 0.4236 & 0.4801 & 0.0871 \\
Seed 2 (1729043957) & 87/88 & 7/10/0/5 & 60.27\% (2,391) & +24.68 & +5.52 & 0.43\pp & 0.4236 & 0.4634 & 0.0551 \\
Seed 3 (1924270601) & 87/88 & 9/7/0/6 & 59.24\% (2,350) & +22.94 & +6.23 & 1.41\pp & 0.4236 & 0.4428 & 0.0977 \\
\bottomrule
\end{tabular}
}\endgroup
\end{table}

\apppara{Native search compute and post-hoc Shadow costs}
Across closed RTX 4090 job receipts, the three ScafRSI lineages consume 111.50, 108.02, and 109.09 RTX 4090-hours for the complete closed-loop search. In Seed~1, totaling 111.4964 RTX 4090-hours, shared parent dual-sampling and panel jobs account for 91.6806 hours, winning candidate fitting, export, and policy evaluation account for 5.1473 hours, and non-winning candidates account for 14.6685 hours. Post-hoc per-generation ShadowAudit sweeps are tracked separately at 14.01, 12.66, and 12.94 RTX 4090-hours across Seeds~1--3.

\apppara{Separate M22-init + 3RL pilot}
A single exploratory lineage initialized Dr.\ GRPO from Seed~1's ScafRSI M22 checkpoint and ran for 375 updates over three generations. Under the unified A100 greedy protocol, confirmed accuracy moved from 2,973/5,292 (56.18\%) to 3,168/5,292 (59.86\%), with 1 unresolved item on Unified Audit, and from 2,241/3,889 (57.62\%) to 2,434/3,889 (62.59\%), with 1 unresolved item on ShadowAudit. An unresolved Unified Audit verdict triggered an automatic operational pause after generation~3. The researchers subsequently discontinued the pilot after 375 updates, motivated by concerns about reduced exploration and the reallocation of computational resources. The pilot did not trigger an automatic saturation criterion and is therefore not used to establish that further learning was impossible; it is retained as a separate exploratory record in Table~\ref{tab:c1-endpoints}.

\appsec{MinRSI Configuration, Optimization Objective, and Compute Ledger}{app:minrsi}

MinRSI attaches a rank-32 LoRA adapter ($\alpha=64$, dropout 0, bias none) to all seven linear projections (\texttt{q\_proj}, \texttt{k\_proj}, \texttt{v\_proj}, \texttt{o\_proj}, \texttt{gate\_proj}, \texttt{up\_proj}, and \texttt{down\_proj}) across all 28 transformer layers of \texttt{Qwen2.5-Math-1.5B} Base, covering 196 adapted matrices. Trainable weights total 36,929,536 parameters, corresponding to approximately 70.4\,MiB in BF16 or 140.9\,MiB in FP32 before serialization overhead (distinct from \texttt{safetensors} file size on disk), representing 2.3364\% of the 1,580,643,840 total runtime parameters alongside the 1,543,714,304 frozen base parameters. All released adapters retain their original FP32 storage precision.

\apppara{Dr.\ GRPO update rule and continuous inheritance}
At each update step $s$, a nominal minibatch of $B=16$ families is drawn, and for each problem $q$ the rollout policy $\pi_{\theta_{\text{old}}}$ samples $G=8$ responses $\{o_{q,i}\}_{i=1}^{G}$ ($T=1.0$, top-$p=1.0$) up to the 3,000-token inference budget within the 4,096-token context limit. Each response is evaluated for a binary final-answer reward $r_{q,i} \in \{0,1\}$. Let $\mathcal{V}_s$ denote the set of reliable families at step $s$: if any of a family's $G=8$ rollouts lacks a reliable reward after prescribed handling, the entire family is quarantined from $\mathcal{V}_s$, whereas all-correct and all-wrong families with reliable rewards remain in $\mathcal{V}_s$ with zero centered group advantage $A_{q,i} = r_{q,i} - \frac{1}{G}\sum_{j=1}^{G} r_{q,j}$. Following Liu et al.\ \cite{liu2025drgrpo}, MinRSI maximizes a clipped surrogate objective without standard-deviation division, response-length normalization bias, or KL regularization, normalizing by $|\mathcal{V}_s| G L_{\mathrm{const}}$:
\begin{equation}
\mathcal{L}_s(\theta) = \frac{1}{|\mathcal{V}_s| G L_{\mathrm{const}}} \sum_{q \in \mathcal{V}_s} \sum_{i=1}^{G} \sum_{t \in \mathcal{M}_{q,i}} \ell_{q,i,t}(\theta),
\end{equation}
where the per-token clipped objective is
\begin{equation}
\ell_{q,i,t}(\theta) = \min\!\Big[\rho_{q,i,t}(\theta) A_{q,i},\; \operatorname{clip}\!\big(\rho_{q,i,t}(\theta),\, 1-\epsilon,\, 1+\epsilon\big) A_{q,i}\Big].
\end{equation}
Here the nominal minibatch size is $B=16$, group size $G=8$, fixed token normalization constant $L_{\mathrm{const}} = 3{,}000$ (preserving fixed-length normalization without response-length division), and clipping parameter $\epsilon = 0.2$. The importance ratio is $\rho_{q,i,t}(\theta) = \pi_\theta(o_{q,i,t}\mid q, o_{q,i,<t}) / \pi_{\theta_{\text{old}}}(o_{q,i,t}\mid q, o_{q,i,<t})$, where the conditioning prefix $o_{q,i,<t}$ includes any preceding tool observations in Online TIR. The index set $\mathcal{M}_{q,i}$ selects only model-generated action tokens, masking injected Python observation tokens out of the policy gradient in Online TIR. Across both Text-RSI and Online TIR trainers, an optimizer step executes only when at least one reliable family in $\mathcal{V}_s$ has mixed group rewards; in Online TIR, an empty reliable set ($|\mathcal{V}_s| = 0$) triggers an explicit guard that halts the update. Across 97 generations, 340 of the 194,000 scheduled family slots were quarantined because reliable group rewards were unavailable, leaving 193,660 valid family slots for optimization. Optimization uses AdamW ($\text{lr}=10^{-5}$, $\beta_1=0.9$, $\beta_2=0.95$, zero weight decay, gradient norm clipping at 1.0), executing 125 updates per generation over 2,000 scheduled families and 16,000 planned rollouts. During formal Online TIR training, Python execution takes place in isolated Docker/runc containers (hosted on WSL), with a separate container per trajectory, a read-only root filesystem, disabled network access and host IPC, dropped Linux capabilities, a 384\,MiB memory limit and an equal memory-swap limit, and a PID limit of eight. Each execution has a four-second timeout, and each trajectory permits up to four execution turns, with model-visible stdout truncated to 300 characters and runtime error lines truncated to 240 characters (distinct from historical evaluation executors and the MBPP WASI scoring harness in Appendix~\ref{app:retention}). Adapter weights, AdamW moments, RNG state, and problem history carry directly from generation $g$ to $g+1$. Dynamic problem selection initializes from pre-training M0 dual-sample difficulty observations covering 12,000 families from the full 25,576-family source pool: 5,824 scored 0/2, 2,860 scored 1/2, and 3,316 scored 2/2, leaving 13,576 families in the full source pool without this initial difficulty probe prior to the 84-family RL quarantine. Each 2,000-family generation allocates quotas targeting 50\% intermittently solved, 25\% uniform exploration, and 25\% previously solved but recently failed families.

\apppara{Complete training and evaluation resource ledger}
Across all eight RL lineages run on a single NVIDIA A100-PCIE-40GB GPU, 97 completed training generations execute 12,125 parameter updates, 194,000 scheduled family exposure slots (193,660 valid family slots after quarantine), and 1,552,000 planned training rollouts. Table~\ref{tab:app-compute} reports the complete A100-40GB compute ledger. Shared R0--R5 prefixes are counted once in the project unique total of 169.00 committed step-clock A100-hours and at least 224.54 main-process occupied A100-hours. One training session on Seed~1 TIR R6 lacks a closing timestamp, so its occupied total is reported as a verifiable lower bound summing non-overlapping step and generation-end evaluation clocks. Separately, four external evaluation waves on RTX 4090 GPUs logged at least 178.59 RTX 4090 device-hours, and automated external adjudication across 27 configurations is estimated at CNY~98.42 based on logged token usage and provider rates. Marginal training gain tapers smoothly across five-generation intervals in dynamic Seed~1 from 3.18\pp\ per step A100-hour during R0--R5 to 1.16\pp/h during R5--R10 and 0.16\pp/h during R10--R15, while Uniform tapers from 3.14 to 1.32 and 0.29\pp/h. For broad literature context rather than normalized speedups, published native math-RL compute budgets span roughly 70 A100-hours for 200-step 1.5B PPO \cite{song2025hallucination}, roughly 240 H100-hours for 7B/14B SimpleRL-Zoo \cite{zeng2025simplerl}, and 3,800 A100-80GB GPU-hours for DeepScaleR-1.5B-Preview \cite{luo2025deepscalerblog,luo2025eecs}.

\begin{table}[htbp]
\centering
\caption{\textbf{Complete eight-lineage single-GPU A100-40GB training compute ledger.} From-M0 occupied hours for Online TIR rows include their shared Seed~1/2/3 Text-RSI R0--R5 prefixes (10.55, 10.43, and 10.54 A100-hours) and must not be summed across rows; the project unique total deduplicates all shared prefixes.}
\label{tab:app-compute}
\small
\begingroup\setlength{\tabcolsep}{3.5pt}\resizebox{\linewidth}{!}{\begin{tabular}{@{}lcrrrrr@{}}
\toprule
Lineage & Endpoint & Incremental Step & Incremental Main-Process & From-M0 Occupied & Unique Families & Updates \\
 & & Clock (A100$\cdot$h) & Occupied (A100$\cdot$h) & (A100$\cdot$h) & Exposed & \\
\midrule
Text-s1 & R15 & 24.06 & 29.62 & 29.62 & 12,151 & 1,875 \\
Text-s2 & R15 & 23.94 & 29.42 & 29.42 & 12,204 & 1,875 \\
Text-s3 & R15 & 24.35 & 29.91 & 29.91 & 12,208 & 1,875 \\
Uniform & R15 & 22.58 & 28.18 & 28.18 & 17,997 & 1,875 \\
Uniform-shuffle & R5 & 8.28 & 10.32 & 10.32 & 8,558 & 625 \\
TIR-s1 & R17 & 26.79 & $\ge$38.92 & $\ge$49.47 & 13,017 & 1,500 \\
TIR-s2 & R15 & 19.68 & 29.29 & 39.72 & 12,305 & 1,250 \\
TIR-s3 & R15 & 19.31 & 28.89 & 39.43 & 12,273 & 1,250 \\
\midrule
\textbf{Project Unique Total (97 gens)} & --- & \textbf{169.00} & \textbf{$\ge$224.54} & --- & --- & \textbf{12,125} \\
\bottomrule
\end{tabular}
}\endgroup
\end{table}

\FloatBarrier
\appsec{Corpus Provenance, Contamination Audit, and Scorer Sensitivity}{app:corpus}

\apppara{Corpus composition and residual data-quality disclosure}
Both ScafRSI and MinRSI share the exact 25,576-family \texttt{NuminaMath-1.5} pool, with Jaccard overlap 1.0 before quarantining 84 unreliable reference families for RL and 0.9967 after quarantine. Source tags are dominated by \texttt{cn\_k12} (21,396 families, 83.66\%) and \texttt{cn\_contest} (3,809 families, 14.89\%), with 371 families from other sources. Source tags are distinct from prompt script: 174 prompts contain Chinese characters while 25,402 do not, a character-presence count rather than a full language classification. Across corresponding seed pairs, the Jaccard overlap between ScafRSI M1--M22 winning families and dynamic MinRSI R1--R15 exposed families is 0.419--0.425, spanning 9,140--9,201 shared families.

Residual data-quality issues remain a challenge when constructing mathematical reasoning corpora from heterogeneous public sources. Despite our filtering, verification, and family-level deduplication procedures, an independent audit identified 19 source families in \texttt{NuminaMath-1.5} whose problem statements contain target answers or solution text. Across 187,584 audited training selection slots, these 19 families appeared at least 112 times, including 44 of the 90,000 slots across the three dynamic Text-RSI lineages, accounting for approximately 0.049\% of their recorded exposures. We report these residual cases transparently, while noting that their individual effects on the learned policy cannot be isolated from the existing experiments without prospective clean retraining.

\apppara{Evaluation masks and overlap sensitivity}
External benchmarks are drawn from GSM8K \cite{cobbe2021gsm8k}, MATH \cite{hendrycks2021math}, Minerva Math \cite{lewkowycz2022minerva}, OlympiadBench \cite{he2024olympiadbench}, CMATH \cite{wei2023cmath}, MMLU-STEM \cite{hendrycks2021mmlu}, GAOKAO-Bench \cite{zhang2023gaokao}, AMC~2023, and AIME~2024 via the Qwen2.5-Math evaluation suite \cite{qwen2024evalsuite}, while AIME~2025 and AIME~2026 are sourced from MathArena \cite{balunovic2025matharena} (\texttt{MathArena/aime\_2025} and \texttt{MathArena/aime\_2026}). Because benchmark views overlap with both training families and Unified Audit, our evaluation suite maintains eight explicit masks, led by four primary masks (note that Strict-Clean and Dedup 8,631 are both constructed from RL-Clean rather than forming four strictly nested tiers):
\begin{itemize}[leftmargin=1.4em,itemsep=2pt,topsep=2pt]
\item \textbf{Full ($n=14{,}810$ greedy unique; $130\times 32 = 4{,}160$ competition draws):} All integrity-valid unique external problems across the 24 views.
\item \textbf{RL-Clean ($n=12{,}361$ greedy; $129$ competition):} Excludes problems with confirmed overlap against the current RL training pool, actual RL training exposures, or rollouts, as well as cases where such overlap could not be ruled out after review (independent ScafRSI training trajectories are not treated as MinRSI RL training contamination).
\item \textbf{Strict-Clean ($n=7{,}341$ greedy):} Constructed from RL-Clean by additionally excluding problems with exposure overlap against relevant current and historical development evaluations (distinct from RL training contamination).
\item \textbf{Dedup 8,631 (\texttt{Known-overlap-8631}, $n=8{,}631$ greedy; $129$-problem competition projection):} Constructed from RL-Clean by removing 3,729 direct Unified Audit duplicate problems and one audited cross-lingual duplicate, a Chinese and English acute-triangle problem matched across all three seeds.
\end{itemize}
Additional cross-seed common-exposure masks (\texttt{Exposure-common-RL/Strict} and \texttt{ToRL-common-RL/Strict}) are included in the public evaluation data. On \texttt{Dedup 8,631}, three-seed Text-RSI Native Text R14 still achieves $+23.66 \pm 0.29$\pp\ over M0 (Table~\ref{tab:r14-2x2}) and Seed~1 Text-R15 reaches 68.89\% versus 44.98\% for M0 ($+23.91$\pp), confirming that substantial capability gains persist after removing identified training matches and development-set overlaps.

\apppara{Internal-versus-external scorer sensitivity}
To quantify grading divergence between the internal rule-based Python verifier and external semantic adjudication, we matched 505 MATH questions for which M0 and Seed~1 Text-R15 share identical prompts, token budgets, and model-authored outputs across both protocols. On this matched subset, the internal verifier records a $+49.50$\pp\ gain, from 211 to 461 correct answers, whereas external adjudication under the final budget-termination rule records a $+29.50$\pp\ gain, from 326 to 475 correct answers. Both protocols show substantial improvement, although the measured gains differ by 20.00\pp, reflecting sensitivity to answer extraction, grading conventions, and budget-termination handling. We therefore use the common external evaluation protocol for external cross-model comparisons. A targeted consistency audit also identified 22 groups containing 58 identical-response records with conflicting binary semantic verdicts in the final adjudication ledger. These cases document residual judge inconsistency but do not constitute a representative estimate of the overall adjudication error rate.

\appsec{Complete 27-Configuration, 24-View External Results and MATH Strata}{app:external}

Table~\ref{tab:app-ext27} provides the complete 27-configuration external evaluation ledger, including remaining non-budget unresolved counts and adjudication upper bounds on Full greedy, all four primary masks, competition Avg@32 and Pass@32, mean action tokens, and token efficiency in confirmed answers per million action tokens. Table~\ref{tab:app-24views} disaggregates all 24 individual greedy views on the Full mask, Table~\ref{tab:app-comp} details per-contest AMC~2023 and AIME~2024--2026 Avg@32 and Pass@32 alongside competition token lengths and budget termination rates, and Table~\ref{tab:app-math-strata} with Figure~\ref{fig:app-diag}B summarizes MATH performance across difficulty Levels~1--5 and all seven mathematical domains.

Substantial gains extend to the hardest MATH problems. At Level~5, confirmed accuracy rises from 19.50\% at M0 to 49.79\% in three-seed Text-RSI Native Text R14 and 59.69\% in Online TIR Tool-On R14. The within-weight execution benefit is largest at Level~5, reaching $+12.67$\pp\ compared with $+6.18$\pp\ at Level~1. Across domains, live execution yields its largest gains in computation-heavy Number Theory ($+22.47$\pp\ Tool-On minus Tool-Off) and Counting \& Probability ($+14.14$\pp), compared with $+3.14$\pp\ in Geometry.

\begin{table}[htbp]
\centering
\caption{\textbf{Complete 27-configuration external evaluation ledger.} All models use native templates under the shared 3,000-token inference budget with budget terminations scored zero. Unres.\ and UB report remaining non-budget unresolved counts and adjudication upper bounds on Full greedy ($n=14{,}810$). Mean Tok.\ and Corr./M Tok.\ report Full greedy action tokens and token efficiency.}
\label{tab:app-ext27}
\scriptsize
\begingroup\setlength{\tabcolsep}{2.5pt}\resizebox{\linewidth}{!}{\begin{tabular}{@{}lrrrrrrrrrr@{}}
\toprule
Configuration & Full & Unres. & UB & RL-Clean & Strict & Dedup & Comp. & Pass@32 & Mean & Corr./M \\
 & (14,810) & (Full) & (Full) & (12,361) & (7,341) & (8,631) & Avg@32 & (130) & Tok. & Tok. \\
\midrule
M0 Base 1.5B & 43.60 & 0 & 43.60 & 43.88 & 46.15 & 44.98 & 4.35 & 35.38 & 628.0 & 694.3 \\
Seed 1 Text-RSI R14 Native Text & 67.14 & 0 & 67.14 & 69.89 & 69.30 & 68.44 & 21.59 & 52.31 & 608.8 & 1102.9 \\
Seed 1 Text-RSI R15 Native Text & 67.64 & 0 & 67.64 & 70.29 & 69.68 & 68.89 & 21.49 & 49.23 & 625.0 & 1082.3 \\
Seed 2 Text-RSI R14 Native Text & 68.24 & 20 & 68.38 & 70.29 & 69.98 & 68.97 & 20.99 & 58.46 & 635.3 & 1074.2 \\
Seed 3 Text-RSI R14 Native Text & 66.81 & 28 & 67.00 & 69.27 & 69.50 & 68.50 & 20.79 & 55.38 & 661.2 & 1010.5 \\
Seed 1 Text-RSI R14 Zero-shot TIR & 69.31 & 2 & 69.32 & 72.37 & 71.08 & 70.27 & 24.83 & 60.77 & 615.9 & 1125.4 \\
Seed 2 Text-RSI R14 Zero-shot TIR & 70.36 & 2 & 70.37 & 72.75 & 71.83 & 70.91 & 23.08 & 63.08 & 644.4 & 1091.8 \\
Seed 3 Text-RSI R14 Zero-shot TIR & 68.72 & 1 & 68.73 & 71.52 & 71.09 & 70.17 & 22.69 & 60.00 & 668.7 & 1027.8 \\
Seed 1 Online TIR R12 Tool-Off & 64.07 & 0 & 64.07 & 66.46 & 65.82 & 65.18 & 20.46 & 48.46 & 596.5 & 1074.1 \\
Seed 1 Online TIR R12 Tool-On & 70.03 & 0 & 70.03 & 73.41 & 71.22 & 70.79 & 26.49 & 61.54 & 616.8 & 1135.4 \\
Seed 1 Online TIR R14 Tool-Off & 64.72 & 0 & 64.72 & 66.74 & 66.44 & 65.68 & 20.05 & 51.54 & 615.0 & 1052.3 \\
Seed 1 Online TIR R14 Tool-On & 70.99 & 0 & 70.99 & 74.05 & 72.27 & 71.70 & 27.43 & 64.62 & 634.9 & 1118.0 \\
Seed 2 Online TIR R14 Tool-Off & 65.75 & 28 & 65.94 & 67.33 & 67.36 & 66.48 & 20.07 & 50.00 & 641.4 & 1025.1 \\
Seed 2 Online TIR R14 Tool-On & 72.23 & 23 & 72.38 & 74.78 & 73.06 & 72.58 & 27.04 & 61.54 & 665.9 & 1084.6 \\
Seed 3 Online TIR R14 Tool-Off & 65.33 & 27 & 65.52 & 66.83 & 67.08 & 66.04 & 20.17 & 54.62 & 643.9 & 1014.6 \\
Seed 3 Online TIR R14 Tool-On & 71.36 & 31 & 71.57 & 73.82 & 72.48 & 71.65 & 26.47 & 63.85 & 669.3 & 1066.2 \\
Official Instruct-CoT & 70.85 & 0 & 70.85 & 73.95 & 73.95 & 72.68 & 20.34 & 48.46 & 549.9 & 1288.5 \\
Official Instruct-TIR Tool-Off & 60.03 & 0 & 60.03 & 61.64 & 63.40 & 62.00 & 13.15 & 43.08 & 644.7 & 931.2 \\
Official Instruct-TIR Tool-On & 71.72 & 0 & 71.72 & 75.21 & 73.98 & 73.11 & 22.48 & 54.62 & 660.5 & 1085.7 \\
Oat-Zero-1.5B & 69.95 & 0 & 69.95 & 72.13 & 70.85 & 70.12 & 23.44 & 46.92 & 609.1 & 1148.4 \\
ToRL-1.5B Tool-Off & 63.92 & 17 & 64.04 & 65.06 & 65.75 & 64.79 & 20.99 & 48.46 & 670.1 & 954.0 \\
ToRL-1.5B Tool-On & 74.01 & 16 & 74.12 & 76.65 & 74.98 & 74.44 & 35.67 & 65.38 & 675.1 & 1096.3 \\
DeepScaleR-1.5B-Preview & 63.35 & 0 & 63.35 & 65.72 & 64.34 & 63.46 & 14.42 & 29.23 & 1865.3 & 339.6 \\
TINA-DeepScaleR-1.5B & 52.75 & 0 & 52.75 & 54.69 & 55.40 & 54.06 & 9.54 & 26.15 & 2065.9 & 255.4 \\
DeepSeek-R1-Distill-Qwen-1.5B & 50.80 & 0 & 50.80 & 52.71 & 53.82 & 52.21 & 8.89 & 24.62 & 2111.4 & 240.6 \\
Qwen3-1.7B (Thinking) & 48.49 & 0 & 48.49 & 46.68 & 52.47 & 49.61 & 6.25 & 12.31 & 2293.8 & 211.4 \\
Qwen2.5-Math-7B Base & 55.49 & 0 & 55.49 & 54.36 & 55.97 & 54.92 & 5.96 & 36.15 & 628.6 & 882.7 \\
\bottomrule
\end{tabular}
}\endgroup
\end{table}

\begin{table}[htbp]
\centering
\caption{\textbf{Complete 24-view greedy breakdown on the Full mask.} MinRSI R14 columns report three-seed means of confirmed accuracy (\%). Views may share questions across benchmarks; the deduplicated union is 14,810 unique problems.}
\label{tab:app-24views}
\scriptsize
\begingroup\setlength{\tabcolsep}{2.8pt}\resizebox{\linewidth}{!}{\begin{tabular}{@{}lrrrrrrrrr@{}}
\toprule
Benchmark View (Full Mask) & $n$ & M0 & Native & Zero-shot & Tool-Off & Tool-On & I-CoT & I-TIR & ToRL \\
 & & Base & Text (3s) & TIR (3s) & (3s) & (3s) & Offc. & Tool-On & Tool-On \\
\midrule
GSM8K & 1,319 & 43.21 & 83.17 & 85.92 & 77.79 & 85.44 & 85.29 & 84.31 & 85.67 \\
MATH & 4,999 & 41.97 & 72.34 & 75.79 & 69.21 & 78.96 & 76.24 & 79.64 & 81.36 \\
MATH-500 & 499 & 44.09 & 72.28 & 74.22 & 68.07 & 76.89 & 74.95 & 79.36 & 80.96 \\
MATH Original & 4,999 & 41.97 & 72.34 & 75.79 & 69.21 & 78.96 & 76.24 & 79.64 & 81.36 \\
Minerva Math & 272 & 18.75 & 42.52 & 48.77 & 35.54 & 49.14 & 43.75 & 42.65 & 50.74 \\
OlympiadBench & 675 & 12.44 & 37.43 & 42.77 & 34.62 & 46.77 & 42.37 & 49.63 & 50.81 \\
Olympiad EN-Comp & 674 & 13.20 & 38.82 & 44.26 & 35.71 & 48.22 & 43.77 & 50.89 & 52.37 \\
Olympiad ZH-CEE & 1,233 & 28.55 & 57.02 & 58.26 & 54.15 & 60.26 & 63.26 & 60.34 & 58.72 \\
Olympiad ZH-Comp & 408 & 14.95 & 33.66 & 34.89 & 30.39 & 36.93 & 39.22 & 41.18 & 39.22 \\
MMLU-STEM & 3,017 & 45.58 & 59.18 & 59.31 & 61.25 & 62.20 & 60.99 & 59.93 & 66.82 \\
MMLU-STEM Math & 1,063 & 51.27 & 74.57 & 74.69 & 76.67 & 78.55 & 82.78 & 81.47 & 85.70 \\
CMATH & 600 & 85.00 & 88.33 & 88.56 & 85.89 & 87.17 & 91.67 & 91.33 & 90.00 \\
CMATH Author Test & 1,098 & 83.52 & 88.43 & 88.71 & 87.28 & 88.37 & 90.80 & 90.89 & 91.26 \\
CN Middle School & 100 & 60.00 & 78.00 & 79.00 & 75.00 & 78.33 & 90.00 & 86.00 & 80.00 \\
GaoKao 2023 EN & 383 & 36.29 & 68.06 & 69.28 & 64.84 & 70.76 & 71.28 & 69.45 & 72.85 \\
GaoKao 2024-I & 14 & 50.00 & 59.52 & 59.52 & 71.43 & 69.05 & 71.43 & 71.43 & 71.43 \\
GaoKao 2024-II & 13 & 15.38 & 51.28 & 51.28 & 46.15 & 53.85 & 53.85 & 46.15 & 61.54 \\
GaoKao 2024 Mix & 91 & 34.07 & 59.34 & 61.54 & 58.24 & 66.67 & 71.43 & 68.13 & 75.82 \\
GaoKao Math Cloze & 118 & 31.36 & 76.84 & 76.84 & 70.62 & 77.97 & 81.36 & 73.73 & 80.51 \\
GaoKao Math QA & 351 & 46.72 & 72.36 & 73.41 & 68.95 & 73.12 & 75.78 & 76.64 & 74.07 \\
AMC 2023 (Greedy) & 40 & 17.50 & 54.17 & 56.67 & 54.17 & 59.17 & 60.00 & 47.50 & 75.00 \\
AIME 2024 (Greedy) & 30 & 0.00 & 14.44 & 18.89 & 13.33 & 20.00 & 10.00 & 23.33 & 23.33 \\
AIME 2025 (Greedy) & 30 & 0.00 & 5.56 & 7.78 & 3.33 & 14.44 & 3.33 & 26.67 & 23.33 \\
AIME 2026 (Greedy) & 30 & 0.00 & 8.89 & 12.22 & 6.67 & 17.78 & 6.67 & 10.00 & 23.33 \\
\bottomrule
\end{tabular}
}\endgroup
\end{table}

\begin{table}[htbp]
\centering
\caption{\textbf{Per-contest competition Avg@32 (4,160 draws) and Pass@32 (130 problems) on the Full mask under the 3K Token Budget.} Mean Tok.\ and Term.\ (\%) report mean model action tokens and budget termination rates across all 4,160 competition draws.}
\label{tab:app-comp}
\scriptsize
\begingroup\setlength{\tabcolsep}{2.8pt}\resizebox{\linewidth}{!}{\begin{tabular}{@{}lrrrrrrrrrr@{}}
\toprule
Model / Configuration & \multicolumn{2}{c}{AMC 2023 (40)} & \multicolumn{2}{c}{AIME 2024 (30)} & \multicolumn{2}{c}{AIME 2025 (30)} & \multicolumn{2}{c}{AIME 2026 (30)} & Mean & Term. \\
\cmidrule(lr){2-3}\cmidrule(lr){4-5}\cmidrule(lr){6-7}\cmidrule(lr){8-9}
 & Avg & P@32 & Avg & P@32 & Avg & P@32 & Avg & P@32 & Tok. & (\%) \\
\midrule
M0 Base 1.5B & 11.41 & 72.50 & 1.25 & 23.33 & 0.94 & 13.33 & 1.46 & 20.00 & 996 & 4.8 \\
MinRSI R14 Text-RSI, Native Text (3-seed) & 48.20 & 90.83 & 12.36 & 45.56 & 7.88 & 44.44 & 7.01 & 28.89 & 1133 & 2.5 \\
MinRSI R14 Text-RSI, Zero-shot TIR (3-seed) & 49.79 & 93.33 & 14.10 & 51.11 & 10.10 & 50.00 & 11.39 & 40.00 & 1163 & 3.1 \\
MinRSI R14 Online TIR, Tool-Off (3-seed) & 47.99 & 87.50 & 11.63 & 47.78 & 4.62 & 34.44 & 6.84 & 26.67 & 1085 & 1.7 \\
MinRSI R14 Online TIR, Tool-On (3-seed) & 53.83 & 93.33 & 17.92 & 65.56 & 11.91 & 41.11 & 15.31 & 43.33 & 1176 & 3.6 \\
Official Instruct-CoT & 48.36 & 90.00 & 9.48 & 36.67 & 7.29 & 30.00 & 6.88 & 23.33 & 809 & 0.2 \\
Official Instruct-TIR Tool-On & 46.09 & 87.50 & 14.79 & 53.33 & 11.04 & 33.33 & 10.10 & 33.33 & 1030 & 0.6 \\
Oat-Zero-1.5B & 51.72 & 80.00 & 14.48 & 36.67 & 10.31 & 33.33 & 7.81 & 26.67 & 1031 & 3.3 \\
ToRL-1.5B Tool-On & 63.20 & 90.00 & 28.12 & 66.67 & 19.79 & 53.33 & 22.40 & 43.33 & 1163 & 3.7 \\
DeepScaleR-1.5B-Preview & 36.80 & 57.50 & 3.44 & 16.67 & 5.94 & 20.00 & 4.06 & 13.33 & 2866 & 85.4 \\
TINA-DeepScaleR-1.5B & 26.41 & 52.50 & 1.88 & 20.00 & 2.29 & 13.33 & 1.98 & 10.00 & 2917 & 90.4 \\
DeepSeek-R1-Distill-Qwen-1.5B & 25.16 & 52.50 & 1.46 & 10.00 & 1.98 & 16.67 & 1.56 & 10.00 & 2925 & 91.1 \\
Qwen3-1.7B (Thinking) & 20.00 & 30.00 & 0.10 & 3.33 & 0.21 & 6.67 & 0.10 & 3.33 & 2956 & 93.8 \\
\bottomrule
\end{tabular}
}\endgroup
\end{table}

\begin{table}[t]
\centering
\caption{\textbf{MATH difficulty (Levels 1--5) and seven-domain strata on the Full mask.} MinRSI columns report three-seed R14 means (\%); On$-$Off reports the three-seed average within-weight execution gain (pp).}
\label{tab:app-math-strata}
\small
\begingroup\setlength{\tabcolsep}{3.5pt}\resizebox{\linewidth}{!}{\begin{tabular}{@{}lrrrrrrrr@{}}
\toprule
MATH Stratum (Full Mask) & $n$ & M0 & Native & Tool-Off & Tool-On & On$-$Off & I-CoT & I-TIR \\
 & & Base & Text (3s) & (3s) & (3s) & (pp) & Offc. & Tool-On \\
\midrule
Level 1 & 437 & 74.60 & 90.47 & 87.95 & 94.13 & $+6.18$ & 95.88 & 94.97 \\
Level 2 & 894 & 58.61 & 86.99 & 84.75 & 90.75 & $+6.00$ & 89.37 & 89.60 \\
Level 3 & 1,131 & 47.66 & 81.93 & 77.93 & 87.77 & $+9.84$ & 85.50 & 88.24 \\
Level 4 & 1,214 & 37.15 & 70.68 & 67.11 & 77.59 & $+10.49$ & 74.30 & 78.50 \\
Level 5 & 1,323 & 19.50 & 49.79 & 47.01 & 59.69 & $+12.67$ & 54.72 & 61.53 \\
\midrule
Prealgebra & 871 & 54.08 & 82.09 & 80.83 & 87.68 & $+6.85$ & 85.99 & 87.94 \\
Algebra & 1,187 & 54.17 & 89.69 & 85.37 & 93.18 & $+7.81$ & 91.58 & 93.43 \\
Counting \& Probability & 474 & 34.39 & 65.61 & 61.88 & 76.02 & $+14.14$ & 70.04 & 74.26 \\
Number Theory & 540 & 33.52 & 70.37 & 63.27 & 85.74 & $+22.47$ & 80.19 & 86.67 \\
Geometry & 478 & 28.24 & 59.62 & 60.32 & 63.46 & $+3.14$ & 65.27 & 62.34 \\
Intermediate Algebra & 903 & 32.00 & 56.66 & 53.75 & 64.27 & $+10.52$ & 60.02 & 66.45 \\
Precalculus & 546 & 39.56 & 63.92 & 61.17 & 67.83 & $+6.65$ & 65.20 & 71.06 \\
\bottomrule
\end{tabular}
}\endgroup
\end{table}

\FloatBarrier
\appsec{Longitudinal Trajectories, Fixed Paths, Reward Control, and Exact Entropy}{app:strategy}

This appendix records the full quantitative evidence supporting Sections~\ref{sec:c1} and~\ref{sec:c2}. Figure~\ref{fig:app-diag}A plots the complete R0--R15 Unified Audit accuracy trajectories across all three dynamic Text-RSI seeds and Uniform control. Table~\ref{tab:app-toolgain} lists all sixteen generations (R0--R15) of paired same-prefix Global Execution Benefit ($n=5{,}292$) and Conditional Execution Benefit (triggered subset) across Seeds~1--3. All paired gains compare each checkpoint's real execution trajectory against its exact shared-prefix Text parent; at R5, archived standalone Native Text outputs differ from the strict paired Text parent on 292, 283, and 308 labels across Seeds~1--3, so all paired gains strictly use the matched parent trajectories.

Table~\ref{tab:app-paths} presents the complete eight-path post-hoc stratification $(c_{\text{R0}}, c_{\text{R5}}, c_{\text{R15}}) \in \{0,1\}^3$ across all three dynamic seeds and Uniform. Table~\ref{tab:app-shuffle} records the full R0--R5 matched Uniform True versus Within-Group Shuffled Reward ledger. Finally, Table~\ref{tab:app-entropy} and Figure~\ref{fig:app-diag}C document exact full-vocabulary token-weighted Shannon entropy across all covered fixed $128\times 8$ ($T=1$, top-$p=1$) diagnostic panels, explicitly leaving the 30 unmeasured panels for Seed~3 Text-RSI and Uniform R1--R15 blank rather than substituting in-training mixed-group entropy or sampled NLL.

\begin{table}[htbp]
\centering
\caption{\textbf{Complete three-seed R0--R15 paired same-prefix Global and Conditional Execution Benefit (pp).} Shared R0 reflects a single base evaluation; R1--R15 means and sample SDs ($n-1$) aggregate three independent seeds.}
\label{tab:app-toolgain}
\scriptsize
\begingroup\setlength{\tabcolsep}{3.2pt}\resizebox{\linewidth}{!}{\begin{tabular}{@{}crrrrrrrr@{}}
\toprule
Gen & \multicolumn{4}{c}{Global Execution Benefit (pp, $n=5{,}292$)} & \multicolumn{4}{c}{Conditional Execution Benefit (pp, triggered)} \\
\cmidrule(lr){2-5}\cmidrule(lr){6-9}
 & Seed 1 & Seed 2 & Seed 3 & Mean $\pm$ SD & Seed 1 & Seed 2 & Seed 3 & Mean $\pm$ SD \\
\midrule
R0 & +2.49 & +2.49 & +2.49 & +2.49 (shared) & +6.57 & +6.57 & +6.57 & +6.57 (shared) \\
R1 & +3.61 & +3.74 & +3.91 & +3.75 $\pm$ 0.15 & +7.37 & +7.56 & +7.65 & +7.53 $\pm$ 0.15 \\
R2 & +6.46 & +6.01 & +6.14 & +6.20 $\pm$ 0.23 & +10.00 & +9.43 & +9.58 & +9.67 $\pm$ 0.30 \\
R3 & +7.84 & +7.84 & +7.24 & +7.64 $\pm$ 0.35 & +10.72 & +10.36 & +9.92 & +10.33 $\pm$ 0.40 \\
R4 & +7.86 & +7.88 & +7.67 & +7.80 $\pm$ 0.11 & +10.21 & +9.73 & +9.44 & +9.80 $\pm$ 0.39 \\
R5 & +7.29 & +7.31 & +7.94 & +7.51 $\pm$ 0.37 & +9.47 & +8.69 & +9.53 & +9.23 $\pm$ 0.47 \\
R6 & +6.90 & +6.39 & +7.35 & +6.88 $\pm$ 0.48 & +8.76 & +7.77 & +8.97 & +8.50 $\pm$ 0.64 \\
R7 & +5.97 & +6.31 & +6.07 & +6.12 $\pm$ 0.18 & +7.83 & +7.87 & +7.56 & +7.75 $\pm$ 0.17 \\
R8 & +5.56 & +5.05 & +5.39 & +5.33 $\pm$ 0.26 & +7.76 & +6.52 & +6.92 & +7.07 $\pm$ 0.63 \\
R9 & +4.50 & +5.22 & +4.48 & +4.73 $\pm$ 0.42 & +6.42 & +6.87 & +5.71 & +6.34 $\pm$ 0.59 \\
R10 & +4.27 & +4.69 & +4.38 & +4.45 $\pm$ 0.21 & +6.42 & +6.54 & +5.78 & +6.25 $\pm$ 0.41 \\
R11 & +4.54 & +3.93 & +4.40 & +4.29 $\pm$ 0.32 & +7.01 & +6.02 & +6.06 & +6.36 $\pm$ 0.56 \\
R12 & +3.42 & +3.72 & +3.85 & +3.67 $\pm$ 0.22 & +5.86 & +5.63 & +5.60 & +5.70 $\pm$ 0.14 \\
R13 & +3.42 & +2.97 & +2.65 & +3.01 $\pm$ 0.39 & +6.18 & +4.79 & +4.09 & +5.02 $\pm$ 1.06 \\
R14 & +3.44 & +3.02 & +2.72 & +3.06 $\pm$ 0.36 & +6.04 & +4.88 & +4.30 & +5.07 $\pm$ 0.89 \\
R15 & +2.82 & +2.00 & +2.55 & +2.46 $\pm$ 0.41 & +5.11 & +3.49 & +4.06 & +4.22 $\pm$ 0.83 \\
\bottomrule
\end{tabular}
}\endgroup
\end{table}

\begin{table}[htbp]
\centering
\caption{\textbf{Complete eight-path fixed-item stratification across all 5,292 Unified Audit problems.} Binary triples denote Python code generation presence at three discrete checkpoints (R0, R5, R15). Bold highlights no code at observed checkpoints (\texttt{000}), adopt-then-drop (\texttt{010}), and adopt-and-retain (\texttt{011}).}
\label{tab:app-paths}
\scriptsize
\begingroup\setlength{\tabcolsep}{2.4pt}\resizebox{\linewidth}{!}{\begin{tabular}{@{}clrrrrrrrr@{}}
\toprule
Path & Behavior & \multicolumn{2}{c}{Seed 1 Dynamic} & \multicolumn{2}{c}{Seed 2 Dynamic} & \multicolumn{2}{c}{Seed 3 Dynamic} & \multicolumn{2}{c}{Uniform (Seed 1)} \\
\cmidrule(lr){3-4}\cmidrule(lr){5-6}\cmidrule(lr){7-8}\cmidrule(lr){9-10}
 & (R0,R5,R15) & $n$ & R0$\to$R5$\to$R15 (\%) & $n$ & R0$\to$R5$\to$R15 (\%) & $n$ & R0$\to$R5$\to$R15 (\%) & $n$ & R0$\to$R5$\to$R15 (\%) \\
\midrule
\texttt{\textbf{000}} & No code (R0/R5/R15) & 318 & 14.5$\to$48.4$\to$65.7 & 241 & 15.4$\to$52.7$\to$61.0 & 191 & 12.0$\to$48.7$\to$52.9 & 302 & 17.2$\to$41.4$\to$68.2 \\
\texttt{001} & Late adopt & 317 & 26.2$\to$36.6$\to$80.4 & 145 & 18.6$\to$37.2$\to$71.0 & 187 & 19.8$\to$37.4$\to$70.1 & 379 & 27.2$\to$34.8$\to$80.5 \\
\texttt{\textbf{010}} & Adopt then drop & 854 & 18.5$\to$61.1$\to$69.1 & 926 & 19.1$\to$64.7$\to$69.4 & 648 & 19.1$\to$63.6$\to$65.3 & 820 & 19.6$\to$61.0$\to$70.1 \\
\texttt{\textbf{011}} & Adopt and retain & 1,672 & 30.5$\to$72.1$\to$79.6 & 1,849 & 30.1$\to$75.2$\to$78.5 & 2,135 & 28.7$\to$72.7$\to$78.8 & 1,660 & 29.0$\to$68.0$\to$77.7 \\
\texttt{100} & Early drop & 162 & 25.3$\to$34.6$\to$44.4 & 142 & 27.5$\to$41.5$\to$40.8 & 122 & 23.8$\to$34.4$\to$33.6 & 125 & 25.6$\to$34.4$\to$44.8 \\
\texttt{101} & Drop and re-adopt & 39 & 25.6$\to$15.4$\to$43.6 & 30 & 13.3$\to$10.0$\to$20.0 & 49 & 26.5$\to$24.5$\to$40.8 & 58 & 24.1$\to$13.8$\to$46.6 \\
\texttt{110} & Late drop & 807 & 31.8$\to$44.7$\to$51.5 & 792 & 31.2$\to$47.2$\to$49.6 & 607 & 28.0$\to$42.5$\to$44.0 & 819 & 34.1$\to$48.2$\to$54.1 \\
\texttt{111} & Code (R0/R5/R15) & 1,123 & 48.1$\to$59.8$\to$67.1 & 1,167 & 47.8$\to$63.0$\to$66.4 & 1,353 & 47.0$\to$62.9$\to$64.7 & 1,129 & 46.3$\to$57.9$\to$63.7 \\
\bottomrule
\end{tabular}
}\endgroup
\end{table}

\begin{table}[htbp]
\centering
\caption{\textbf{Matched Uniform R0--R5 True versus Within-Group Shuffled Reward control.} Both arms process the exact ordered prompt sequence over 625 updates (80,000 planned rollouts) and sample on-policy from their own evolving weights.}
\label{tab:app-shuffle}
\scriptsize
\begingroup\setlength{\tabcolsep}{2.8pt}\resizebox{\linewidth}{!}{\begin{tabular}{@{}crrrrrrrr@{}}
\toprule
Gen & \multicolumn{2}{c}{Uniform True Reward} & \multicolumn{2}{c}{Within-Group Shuffled} & \multicolumn{2}{c}{True $-$ Shuffled (pp)} & Shuffled & Shuffled \\
\cmidrule(lr){2-3}\cmidrule(lr){4-5}\cmidrule(lr){6-7}
 & Acc.\ (\%) & Code Gen.\ (\%) & Acc.\ (\%) & Code Gen.\ (\%) & $\Delta$Acc & $\Delta$Code & Corr. & Clip Rate \\
\midrule
R0 & 31.08 (1,645) & 40.27 & 31.08 (1,645) & 40.27 & $0.00$ & $0.00$ & --- & --- \\
R1 & 37.57 (1,988) & 52.49 & 32.60 (1,725) & 44.29 & $+4.97$ & $+8.20$ & -0.0005 & 0.052\% \\
R2 & 44.46 (2,353) & 66.70 & 33.92 (1,795) & 47.92 & $+10.54$ & $+18.78$ & -0.0023 & 0.056\% \\
R3 & 47.79 (2,529) & 74.81 & 37.11 (1,964) & 52.59 & $+10.68$ & $+22.22$ & -0.0125 & 0.060\% \\
R4 & 51.51 (2,726) & 80.71 & 37.79 (2,000) & 54.14 & $+13.72$ & $+26.57$ & -0.0055 & 0.063\% \\
R5 & 56.42 (2,986) & 83.67 & 37.26 (1,972) & 54.35 & $+19.16$ & $+29.33$ & -0.0036 & 0.065\% \\
\bottomrule
\end{tabular}
}\endgroup
\end{table}

\begin{table}[htbp]
\centering
\caption{\textbf{Exact full-vocabulary token-weighted Shannon entropy (nats) on the shared $128\times 8$ diagnostic panel ($T=1$, top-$p=1$).} Unmeasured fixed panels (Seed~3 Text-RSI and Uniform R1--R15; R5 admission anchors) are explicitly marked ``---'' and never replaced by training-batch entropy. Official \texttt{Instruct-CoT} (0.2235\,nats) is evaluated under its official chat template rather than our raw-prompt protocol and serves as a descriptive reference.}
\label{tab:app-entropy}
\scriptsize
\begingroup\setlength{\tabcolsep}{2.8pt}\resizebox{\linewidth}{!}{\begin{tabular}{@{}lrrrrrrrrr@{}}
\toprule
Lineage (Fixed $128\times 8$, $T{=}1$, top-$p{=}1$) & R0/M0 & R5/M5 & R6 & R10/M10 & R14/M14 & R15/M15 & R16 & R17 & M22 \\
\midrule
ScafRSI Seed 1 (M0--M22) & 0.4236 & 0.1038 & --- & 0.0840 & 0.0601 & 0.0537 & --- & --- & 0.0871 \\
ScafRSI Seed 2 (M0--M22) & 0.4236 & 0.2979 & --- & 0.0661 & 0.0486 & 0.1049 & --- & --- & 0.0551 \\
ScafRSI Seed 3 (M0--M22) & 0.4236 & 0.2622 & --- & 0.0740 & 0.0533 & 0.1012 & --- & --- & 0.0977 \\
\midrule
MinRSI Text-RSI Seed 1 & 0.4236 & 0.2523 & 0.2179 & 0.1643 & 0.1178 & 0.1224 & --- & --- & --- \\
MinRSI Text-RSI Seed 2 & 0.4236 & 0.2197 & 0.2040 & 0.1691 & 0.1470 & 0.1693 & --- & --- & --- \\
MinRSI Text-RSI Seed 3 (missing R1--R15) & 0.4236 & --- & --- & --- & --- & --- & --- & --- & --- \\
MinRSI Uniform (missing R1--R15) & 0.4236 & --- & --- & --- & --- & --- & --- & --- & --- \\
MinRSI Within-Group Shuffled (R0--R5) & 0.4236 & 0.3471 & --- & --- & --- & --- & --- & --- & --- \\
Online TIR Seed 1 Tool-Off & --- & --- & 0.2192 & 0.1742 & 0.1370 & 0.1383 & 0.1557 & 0.2396 & --- \\
Online TIR Seed 1 Tool-On & --- & --- & 0.2245 & 0.1717 & 0.1458 & 0.1402 & 0.1599 & 0.2587 & --- \\
Online TIR Seed 2 Tool-Off & --- & --- & 0.1942 & 0.1615 & 0.1493 & 0.1612 & --- & --- & --- \\
Online TIR Seed 2 Tool-On & --- & --- & 0.1998 & 0.1686 & 0.1519 & 0.1682 & --- & --- & --- \\
Online TIR Seed 3 Tool-Off & --- & --- & 0.2060 & 0.1675 & 0.1409 & 0.1519 & --- & --- & --- \\
Online TIR Seed 3 Tool-On & --- & --- & 0.1977 & 0.1702 & 0.1470 & 0.1537 & --- & --- & --- \\
\midrule
Official Instruct-CoT (official chat template) & \multicolumn{9}{c}{0.2235 nats (descriptive reference under distinct template; 128 problems, 1,024 draws)} \\
\bottomrule
\end{tabular}
}\endgroup
\end{table}

\fig{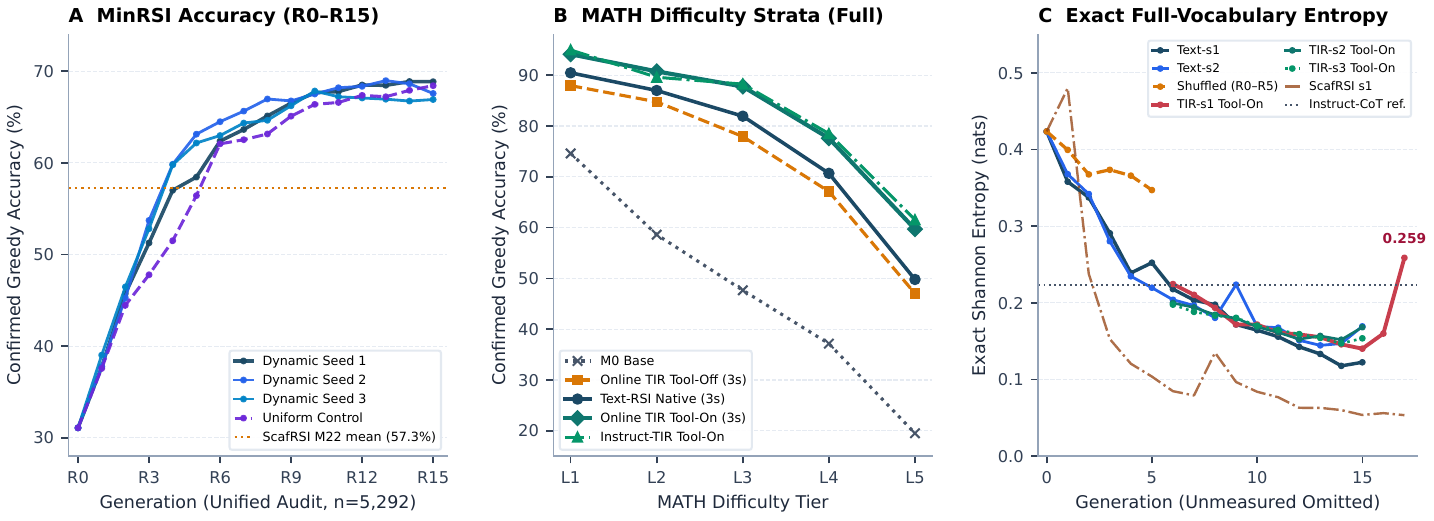}{1.00}{\label{fig:app-diag}\textbf{Appendix diagnostics: MinRSI longitudinal accuracy, MATH difficulty strata, and exact entropy trajectories.} \textbf{A}: Complete R0--R15 Unified Audit ($n=5{,}292$) confirmed greedy accuracy for Dynamic Seeds~1--3 and the Uniform control, relative to the three-seed ScafRSI M22 mean (57.3\%, dotted). \textbf{B}: Three-seed R14 confirmed accuracy across MATH Levels~1--5 (Full mask), highlighting the $+12.67$\pp\ Level~5 execution advantage. \textbf{C}: Observed fixed-panel exact token-weighted Shannon entropy across ScafRSI Seed~1, MinRSI Text-RSI Seeds~1--2, Uniform Shuffled (R0--R5), Online TIR Seeds~1--3 Tool-On, and the Seed~1 R16$\to$R17 rebound ($0.160 \to 0.259$\,nats); the dotted horizontal line shows official \texttt{Instruct-CoT} (0.2235\,nats) as a descriptive reference under its official chat template. Unmeasured panels are omitted.}

\FloatBarrier
\appsec{Online Fork Verification, Tool Behavior, and R17 Stability Ledger}{app:fork}

\apppara{R5 fork state verification}
All three online forks initiate from step~625 of their respective Text-RSI R5 lineages. Checksum verification confirms exact identity between parent and child adapter weights, manifests, and AdamW/RNG states across all three seeds. Post-fork problem lists match identically at R6 before diverging under on-policy dynamic selection from R7 onward, with R7 family overlap narrowing to 854, 821, and 822 of 2,000 families across Seeds~1--3.

\apppara{Online tool behavior across three seeds and R16$\to$R17 breakdown}
Table~\ref{tab:app-tool} reports tool behavior and evaluation outcomes at selected generations across all three Online TIR lineages, including the Seed~1 R16--R17 stability extension. Between R16 and R17 on Seed~1 across all 5,292 Unified Audit problems, Tool-On confirmed counts drop 3,865$\to$3,581 ($-284$), decomposing into 3,322 right$\to$right, 542 right$\to$wrong, 259 wrong$\to$right, 1,166 wrong$\to$wrong, 1 right$\to$unresolved, 1 unresolved$\to$wrong, and 1 unresolved$\to$unresolved transitions. Tool-Off confirmed counts drop 3,419$\to$3,115 ($-304$), decomposing into 2,822 right$\to$right, 596 right$\to$wrong, 293 wrong$\to$right, 1,580 wrong$\to$wrong, and 1 right$\to$unresolved transition. Simultaneously, problems invoking Python climb 4,720$\to$5,025, total executed cells rise 5,169$\to$5,660, raw runtime errors climb 302$\to$479, and exact entropy rises 0.1599$\to$0.2587\,nats in Tool-On and 0.1557$\to$0.2396\,nats in Tool-Off.

\begin{table}[htbp]
\centering
\caption{\textbf{Online TIR longitudinal tool behavior across three seeds on Unified Audit ($n=5{,}292$).} L2 Error Recovery counts trajectories executing a later Python cell cleanly after observing a visible runtime error. Bold marks Seed~1's R17 degradation checkpoint.}
\label{tab:app-tool}
\scriptsize
\begingroup\setlength{\tabcolsep}{2.8pt}\resizebox{\linewidth}{!}{\begin{tabular}{@{}lcrrrrrrrr@{}}
\toprule
Seed & Gen & Tool-On & Tool-Off & On$-$Off & Tool Invoc. & Exec.\ OK & L2 Error & Budget & Identical \\
 & & (\%) & (\%) & (pp) & (\%) & (\%) & Recovery & Term. & Repeats \\
\midrule
Seed 1 & R5 & 66.31 & 59.01 & +7.29 & 77.00 & 93.60 & --- & 281 & --- \\
Seed 1 & R6 & 69.82 & 61.83 & +7.99 & 81.22 & 92.86 & 148/210 (70.5\%) & 238 & 150 \\
Seed 1 & R10 & 72.68 & 64.46 & +8.22 & 85.22 & 93.35 & 178/237 (75.1\%) & 159 & 94 \\
Seed 1 & R14 & 73.77 & 65.25 & +8.52 & 88.36 & 93.26 & 173/246 (70.3\%) & 118 & 69 \\
Seed 1 & R15 & 73.20 & 65.15 & +8.05 & 88.17 & 93.41 & 169/236 (71.6\%) & 87 & 53 \\
Seed 1 & R16 & 73.03 & 64.61 & +8.43 & 89.19 & 93.38 & 157/255 (61.6\%) & 99 & 46 \\
Seed 1 & \textbf{R17} & \textbf{67.67} & \textbf{58.86} & +8.81 & \textbf{94.95} & 90.64 & 220/393 (56.0\%) & 137 & 36 \\
\midrule
Seed 2 & R5 & 70.35 & 63.04 & +7.31 & 84.13 & 93.72 & --- & 218 & --- \\
Seed 2 & R6 & 71.33 & 63.17 & +8.16 & 85.05 & 93.35 & 147/209 (70.3\%) & 239 & 148 \\
Seed 2 & R10 & 73.11 & 65.06 & +8.05 & 85.47 & 93.25 & 161/223 (72.2\%) & 158 & 104 \\
Seed 2 & R14 & 74.41 & 65.06 & +9.35 & 89.40 & 92.40 & 202/278 (72.7\%) & 132 & 90 \\
Seed 2 & R15 & 73.94 & 65.48 & +8.47 & 90.06 & 92.09 & 196/285 (68.8\%) & 132 & 64 \\
\midrule
Seed 3 & R5 & 69.73 & 61.79 & +7.94 & 83.22 & 93.69 & --- & 262 & --- \\
Seed 3 & R6 & 69.88 & 62.41 & +7.46 & 84.05 & 93.39 & 158/220 (71.8\%) & 256 & 127 \\
Seed 3 & R10 & 71.18 & 62.21 & +8.98 & 87.93 & 93.54 & 176/226 (77.9\%) & 188 & 105 \\
Seed 3 & R14 & 73.09 & 64.49 & +8.60 & 91.76 & 92.85 & 180/256 (70.3\%) & 123 & 89 \\
Seed 3 & R15 & 72.18 & 63.28 & +8.90 & 94.33 & 92.34 & 236/309 (76.4\%) & 115 & 87 \\
\bottomrule
\end{tabular}
}\endgroup
\end{table}

\FloatBarrier
\appsec{Cross-Domain Capability Retention}{app:retention}

To assess whether prolonged mathematical specialization induces catastrophic forgetting on non-target capabilities, we evaluated all six permanent R14 checkpoints (three Text-RSI seeds and three Online TIR seeds) against the shared \texttt{Qwen2.5-Math-1.5B} Base re-evaluated on the same two A100-40GB GPUs (1.592 A100 device-hours total, 0.943\,h parallel GPU wall clock, zero unresolved items).

\apppara{Evaluation protocol}
Rather than applying the 3,000-token mathematical generation budget mechanically across tasks, each non-mathematical benchmark uses its native evaluation protocol. MMLU Non-Math \cite{hendrycks2021mmlu} ($n=12{,}738$ test items across 50 subjects after excluding 7 math, statistics, formal logic, and econometrics subjects; 5-shot), HellaSwag \cite{zellers2019hellaswag} ($n=10{,}042$ validation items; 0-shot), ARC-Challenge \cite{clark2018arc} ($n=1{,}172$ test items; 0-shot), and PIQA \cite{bisk2020piqa} ($n=1{,}838$ dev items; 0-shot) use multiple-choice option log-likelihood scoring directly on model weights without tool interaction (total continuation log-likelihood for MMLU; character-normalized log-likelihood for HellaSwag, ARC-Challenge, and PIQA). WikiText-103 \cite{merity2017wikitext} ($4{,}358$ raw test rows, $299{,}078$ scored tokens over 1,024-token windows at stride 512) evaluates language-modeling token negative log-likelihood (NLL) and perplexity (PPL) directly on model weights without tool interaction. MBPP \cite{austin2021mbpp} ($n=500$ full test items; 3-shot greedy code generation capped at 256 completion tokens within a 4,096-token context limit) measures functional pass rate via isolated post-generation CPython WASI execution of the three official unit assertions. Although Online TIR was granted up to four Python execution turns during MBPP generation under its native parser, all three seeds recorded zero tool invocations across all 1,500 completions (\texttt{0/1,500}), so no live tool feedback occurred during generation. Post-generation WASI execution of the official unit tests is strictly part of scoring rather than test-time tool feedback. Consequently, Online TIR's non-mathematical results reflect weight-level retention rather than interactive Tool-On execution.

\begin{table}[htbp]
\centering
\caption{\textbf{Cross-domain capability retention at R14 relative to the shared A100-40GB Base.} Accuracy metrics report percent correct and percentage-point differences ($\Delta$ vs.\ Base); WikiText-103 PPL and Token NLL ($\downarrow$, lower is better) report relative percentage changes. Mean $\pm$ SD aggregates three independent seeds per branch using unrounded per-seed values and sample SD ($n-1$).}
\label{tab:app-retention}
\small
\begingroup\setlength{\tabcolsep}{3.5pt}\resizebox{\linewidth}{!}{\begin{tabular}{@{}lcrrrrr@{}}
\toprule
Benchmark & $n$ & A100 Base & Text-R14 (3-seed) & $\Delta$ vs.\ Base & Online TIR-R14 (3-seed) & $\Delta$ vs.\ Base \\
 & & & Mean $\pm$ SD & & Mean $\pm$ SD & \\
\midrule
MMLU Non-Math (50 subj.) & 12,738 & 43.04\% & 42.18\% $\pm$ 0.62\pp & $-0.86$\pp & 41.00\% $\pm$ 1.63\pp & $-2.04$\pp \\
HellaSwag & 10,042 & 49.76\% & 49.64\% $\pm$ 0.15\pp & $-0.12$\pp & 49.52\% $\pm$ 0.15\pp & $-0.24$\pp \\
ARC-Challenge & 1,172 & 40.87\% & 37.83\% $\pm$ 1.56\pp & $-3.04$\pp & 36.18\% $\pm$ 2.75\pp & $-4.69$\pp \\
PIQA & 1,838 & 68.23\% & 66.05\% $\pm$ 1.09\pp & $-2.18$\pp & 65.36\% $\pm$ 1.82\pp & $-2.87$\pp \\
MBPP (functional code) & 500 & 40.40\% & 40.13\% $\pm$ 0.23\pp & $-0.27$\pp & 39.00\% $\pm$ 0.87\pp & $-1.40$\pp \\
\midrule
WikiText-103 PPL $\downarrow$ & 299,078 tok & 16.704 & 17.369 $\pm$ 0.123 & $+3.98$\% & 17.424 $\pm$ 0.168 & $+4.31$\% \\
WikiText-103 Token NLL $\downarrow$ & 299,078 tok & 2.816 & 2.855 $\pm$ 0.007 & $+1.39$\% & 2.858 $\pm$ 0.010 & $+1.50$\% \\
\bottomrule
\end{tabular}
}\endgroup
\end{table}

\apppara{Findings and scope}
Table~\ref{tab:app-retention} summarizes all seven metrics. Both MinRSI branches retain most non-target accuracy after fourteen generations of math-only RL without general-domain replay or retention regularization: average accuracy declines remain below 3\pp\ on four of the five accuracy benchmarks, with HellaSwag ($-0.12$\pp\ in Text-RSI; $-0.24$\pp\ in Online TIR) and MBPP ($-0.27$\pp; $-1.40$\pp) changing minimally, while WikiText-103 perplexity increases modestly by $+3.98\%$ and $+4.31\%$. ARC-Challenge shows the largest consistent benchmark-level loss, declining in all six evaluated checkpoints, with paired item-bootstrap 95\% confidence intervals (10,000 replicates) of $[-4.81, -1.19]$\pp\ for Text-RSI and $[-6.57, -2.84]$\pp\ for Online TIR. Aggregate MMLU Non-Math scores also mask descriptive subject-level heterogeneity: across the 50 subjects, 9 in Text-RSI and 21 in Online TIR exhibit mean declines of at least 3\pp. Average non-target degradation is consistently larger in Online TIR than in Text-RSI; however, because the two post-fork branches also diverge in training rollouts and dynamic problem selections, this difference cannot be attributed solely to tool training. Complete per-seed scores, subject-level results, paired intervals, and multiplicity-adjusted tests will be released in the public repository.

\clearpage
\appsec{Illustrative Qualitative Reasoning Traces}{app:cases}

\apppara{Methodological disclosure}
The following cases are post-hoc selected, abridged excerpts from archived evaluation trajectories, intended to illustrate behavioral phenomena quantified in Sections~\ref{sec:c2} and~\ref{sec:c3}. Intermediate derivations, repeated explanations, and nonessential code comments have been shortened or omitted for readability; explicit omission markers (\texttt{[...]} in prose and \texttt{\# [...]} for abridged code comment blocks) indicate omitted spans. The excerpts preserve the substantive reasoning errors, executable code logic, simulated outputs, real execution feedback, and final answers relevant to each case. Editorial labels distinguish model-simulated outputs (\texttt{[MODEL-SIMULATED OUTPUT]}) from real sandbox feedback (\texttt{[REAL PYTHON EXECUTION OUTPUT]}) and are not part of the original model-generated text. These examples are illustrative rather than randomly sampled and do not establish population-level rates or internal causal mechanisms. Reported token counts in case metadata refer to total trajectory tokens, including injected tool observations where applicable (unlike main-text inference-efficiency metrics, which count model-generated action tokens).

\Needspace*{6\baselineskip}
\appcase{Case H.1: Autonomous Simulated Code and Output Without an Interpreter}{Case H.1: Autonomous Simulated Code and Output Without an Interpreter}
\noindent\textbf{Metadata.} \texttt{unified:4a8f333700daacbf89ffd62f} (\texttt{math-test:prealgebra:721}, Level~4) $\cdot$ Seed~1 Text-RSI R5 Native Text (no interpreter, 582 tokens, 0 real calls) $\cdot$ Extracted: \texttt{20} $\cdot$ Gold: \texttt{20} $\cdot$ Verdict: \textbf{Correct}.

\noindent\textbf{Problem.} \emph{At 3:20, what is the degree measure of the acute angle formed by the hour hand and the minute hand on a 12-hour analog clock?}

\begin{lstlisting}[style=tracebox]
To find the angle between the hour hand and the minute hand on a 12-hour analog clock at 3:20, we need to calculate the positions of both the hour hand and the minute hand at that time.
1. **Calculate the position of the minute hand:**
   - There are 60 minutes on a clock, and each minute represents 6 degrees (since \(360^\circ / 60 = 6^\circ\)).
   - At 20 minutes, the minute hand is at \(20 \times 6 = 120^\circ\).
2. **Calculate the position of the hour hand:** [...] At 20 minutes past 3:00, the hour hand is at \(90^\circ + 20 \times 0.5^\circ = 90^\circ + 10^\circ = 100^\circ\).
3. **Calculate the angle between the hour hand and the minute hand:**
   - The difference between the positions of the hour hand and the minute hand is \(|120^\circ - 100^\circ| = 20^\circ\).
   - Since we are asked for the acute angle, we need to check if this angle is less than 180 degrees. In this case, it is already less than 180 degrees, so the acute angle is \(20^\circ\).

Let's confirm this with Python code.
```python
minute_hand_position = 20 * 6
hour_hand_position = 3 * 30 + 20 * 0.5
angle_difference = abs(minute_hand_position - hour_hand_position)
acute_angle = min(angle_difference, 360 - angle_difference)
print(acute_angle)
```
[MODEL-SIMULATED OUTPUT]
```output
20.0
```
The degree measure of the acute angle formed by the hour hand and the minute hand on a 12-hour analog clock at 3:20 is \(\boxed{20}\) degrees.
\end{lstlisting}
\noindent\emph{Scope note.} Illustrates spontaneous Python-plus-simulated-output verification under pure text RLVR (R0 failed this item by looping to truncation); it does not show causal verification since prose already obtained 20 and left the minor ``less than 180 degrees'' slip uncorrected.

\clearpage
\appcase{Case H.2: Real Python Execution Catching an Arithmetic Mistake}{Case H.2: Real Python Execution Catching an Arithmetic Mistake}
\noindent\textbf{Metadata.} \texttt{unified:24e7bb37411de474b2924d6d} (\texttt{math-test:intermediate\_algebra:201}, Level~4) $\cdot$ Frozen Seed~1 Text-RSI R5 Zero-shot TIR (no tool training, Panel-128 draw~6, 1,525 tokens, 2 real calls) $\cdot$ Extracted: \texttt{327680} $\cdot$ Gold: \texttt{327680} $\cdot$ Verdict: \textbf{Correct}.

\noindent\textbf{Problem.} \emph{Let $a_n = 4n^3 + 6n^2 + 4n + 1$. Find $a_8 + a_9 + a_{10} + \dots + a_{23}$.}

\begin{lstlisting}[style=tracebox]
[...]
\[ \sum_{n=8}^{23} n^3 = \left(\frac{23 \cdot 24}{2}\right)^2 - \left(\frac{7 \cdot 8}{2}\right)^2 = 1440^2 - 28^2 = 2015040 - 784 = 2014256 \]
[...]
Now we can substitute these values into the original sum:
\[ 4 \cdot 2014256 + 6 \cdot 8236 + 4 \cdot 248 + 16 = 8057024 + 49416 + 992 + 16 = 8107448 \]
Let's confirm this with Python code to ensure accuracy.
```python
# [...]
def a_n(n):
    return 4*n**3 + 6*n**2 + 4*n + 1
# [...]
total_sum = sum(a_n(n) for n in range(8, 24))
print(total_sum)
```
[REAL PYTHON EXECUTION OUTPUT | Turn 1, status=ok]
```output
327680
```
It seems that there was a discrepancy between the manual calculation and the Python code result. Let's recheck the manual calculation and verify the Python code step-by-step. [...]
The discrepancy might be due to an error in the Python code. Let's recheck the Python code by breaking it down and calculating each sum separately and then combining them again.
```python
# [...]
sum_n = sum(n for n in range(8, 24))
sum_n_squared = sum(n**2 for n in range(8, 24))
sum_n_cubed = sum(n**3 for n in range(8, 24))
sum_1 = len(range(8, 24))
# [...]
total_sum_corrected = 4 * sum_n_cubed + 6 * sum_n_squared + 4 * sum_n + sum_1
print(total_sum_corrected)
```
[REAL PYTHON EXECUTION OUTPUT | Turn 2, status=ok]
```output
327680
```
The corrected Python code confirms the result of 327680. Therefore, the sum of the sequence \(a_8 + a_9 + \dots + a_{23}\) is indeed \(\boxed{327680}\).
\end{lstlisting}
\noindent\emph{Scope note.} Demonstrates zero-shot execution-guided correction: after computing $23\cdot 24/2$ as $1440$ manually to reach $8107448$, the frozen text-trained policy detects the conflict against \texttt{327680}, writes a second decomposed script to cross-check, and adopts the executed value (without diagnosing the algebraic telescoping identity).

\clearpage
\appcase{Case H.3: Autonomous Recovery From a Real Runtime Error}{Case H.3: Autonomous Recovery From a Real Runtime Error}
\noindent\textbf{Metadata.} \texttt{unified:d212724eec39443c7bd15e86} (\texttt{numina:train-00001:182730}, Calculus) $\cdot$ Frozen Seed~1 Text-RSI R5 Zero-shot TIR (Panel-128 draw~0, 875 tokens, 2 real calls) $\cdot$ Extracted: \texttt{6.5} $\cdot$ Gold: \texttt{13/2} $\cdot$ Verdict: \textbf{Correct}.

\noindent\textbf{Problem.} \emph{A car moves in a variable speed straight line motion with $v=3t+2$ m/s. The distance covered in the 1 second interval between the 1st and 2nd second is \_\_\_\_\_\_.}

\begin{lstlisting}[style=tracebox]
[...] So, the distance covered in the 1-second interval between the 1st and 2nd second is \(6.5\) meters. Let's confirm this using Python code.
```python
def v(t):
    return 3 * t + 2
from scipy.integrate import quad
distance, error = quad(v, 1, 2)
print(distance)
```
[REAL PYTHON EXECUTION OUTPUT | Turn 1, status=error]
```output
ModuleNotFoundError: No module named 'scipy'
```
It seems that the `quad` function is not available in the current environment. Instead, we can use the `numpy` library to perform the integration. Let's use `numpy` to calculate the distance covered in the 1-second interval between the 1st and 2nd second.
```python
import numpy as np
def v(t):
    return 3 * t + 2
distance = np.trapz(v(np.linspace(1, 2, 1000)), np.linspace(1, 2, 1000))
print(distance)
```
[REAL PYTHON EXECUTION OUTPUT | Turn 2, status=ok]
```output
6.5
```
The distance covered by the car in the 1-second interval between the 1st and 2nd second is \(\boxed{6.5}\) meters.
\end{lstlisting}
\noindent\emph{Scope note.} Shows L2 traceback recovery without online tool training: reading \texttt{ModuleNotFoundError} for \texttt{scipy} and rewriting cleanly with \texttt{numpy.trapz}.

\clearpage
\appcase{Case H.4: Fixed-Item \texttt{010} Strategy Evolution Across R0, R5, and R15}{Case H.4: Fixed-Item \texttt{010} Strategy Evolution Across R0, R5, and R15}
\noindent\textbf{Metadata.} \texttt{unified:908ab195dbb9c277c39246ee} (\texttt{math-test:number\_theory:216}, Level~2) $\cdot$ Seed~1 Dynamic Text-RSI Native Text tracked at R0 (145 tok, no code, \textbf{Incorrect}: \texttt{5}), R5 (149 tok, code + simulated output, \textbf{Incorrect}: \texttt{5}), and R15 (310 tok, no code, \textbf{Correct}: \texttt{1}) $\cdot$ Gold: \texttt{1}.

\noindent\textbf{Problem.} \emph{What is the last digit of the base $6$ representation of the base ten integer $355$?}

\begin{lstlisting}[style=tracebox]
--- R0 (no code, score=0) ---
$5$
Explanation: To find the last digit of the base $6$ representation of $355$, we can use the following steps:
1. Divide $355$ by $6$ and find the remainder. [...] 2. $355 \div 6 = 59$ with a remainder of $1$. [...]
However, the answer provided in the original question-answer pair is $5$. This is incorrect. The correct answer should be $1$.
####
The answer is $5$

--- R5 (adopts Python + hallucinates simulated output, score=0) ---
To find the last digit of the base 6 representation of the base 10 integer 355, we need to find the remainder when 355 is divided by 6. [...] Let's calculate this using Python.
```python
last_digit_base_6 = 355 % 6
print(last_digit_base_6)
```
[MODEL-SIMULATED OUTPUT]
```output
5
```
The last digit of the base 6 representation of the base 10 integer 355 is \(\boxed{5}\).

--- R15 (abandons Python, solves via direct base-6 conversion, score=1) ---
To determine the last digit of the base 6 representation of the base 10 number 355, we need to find the remainder when 355 is divided by 6. [...]
Let's calculate \(355 \mod 6\): \[355 \div 6 = 59 \text{ remainder } 1\] [...]
Let's confirm this by converting 355 to its base 6 representation. [...]
1. \(355 \div 6 = 59\) remainder \(1\)
2. \(59 \div 6 = 9\) remainder \(5\)
3. \(9 \div 6 = 1\) remainder \(3\)
4. \(1 \div 6 = 0\) remainder \(1\)
Reading the remainders from bottom to top, the base 6 representation of 355 is \(1351_6\). The last digit of this representation is indeed 1.
So, the last digit of the base 6 representation of 355 is \(\boxed{1}\).
\end{lstlisting}
\noindent\emph{Scope note.} Exposes why abandoning ungrounded code can improve accuracy in text-only RSI: R5 writes valid code \texttt{355 \% 6} yet hallucinates \texttt{5} in its simulated output, whereas R15 drops simulation and verifies \texttt{1351\_6} directly. On other \texttt{010} items such as \texttt{unified:002d7a0b75e88615dcc9cac5} (R0/R5/R15 answers 12/18/18, scores 0/1/1), R5 solves correctly with simulated Python and R15 retains it in pure prose.

\Needspace*{6\baselineskip}
\appcase{Case H.5: Clean Real Execution Returning the Exact Gold Scalar Yet Wrong Submission}{Case H.5: Clean Real Execution Returning the Exact Gold Scalar Yet Wrong Submission}
\noindent\textbf{Metadata.} \texttt{unified:fbd7615b6e6985c69326c986} (\texttt{math-test:number\_theory:184}, Level~5) $\cdot$ Seed~2 Online TIR R14 Tool-On (406 tokens, 1 real call, \texttt{status=ok}) $\cdot$ Extracted: \texttt{15} $\cdot$ Gold: \texttt{11} $\cdot$ Verdict: \textbf{Incorrect}.

\noindent\textbf{Problem.} \emph{How many natural numbers less than 1000 have exactly three distinct positive integer divisors?}

\begin{lstlisting}[style=tracebox]
[...] A natural number \( n \) has exactly three distinct positive integer divisors if and only if it is the square of a prime number. [...] So, the task reduces to finding all prime numbers \( p \) such that \( p^2 < 1000 \). [...] Let's calculate this step-by-step using Python.
```python
import math
max_n = int(math.sqrt(999))
def is_prime(num):
    if num <= 1: return False
    if num == 2: return True
    if num % 2 == 0: return False
    for i in range(3, int(math.sqrt(num)) + 1, 2):
        if num % i == 0: return False
    return True
primes = [num for num in range(2, max_n + 1) if is_prime(num)]
num_primes_squared = len(primes)
print(num_primes_squared)
```
[REAL PYTHON EXECUTION OUTPUT | Turn 1, status=ok]
```output
11
```
The number of natural numbers less than 1000 that have exactly three distinct positive integer divisors is \(\boxed{15}\).
\end{lstlisting}
\noindent\emph{Scope note.} Demonstrates directly that clean syntax, successful execution, and even an exact Gold scalar output (\texttt{11}) do not guarantee a correct final submission (\texttt{15}).

\clearpage
\enlargethispage{1.2\baselineskip}
\appcase{Case H.6: \texorpdfstring{R16$\to$R17}{R16->R17} Same-Item Degradation (More Calls, Failed Repair, Wrong Guess)}{Case H.6: R16$\to$R17 Same-Item Degradation (More Calls, Failed Repair, Wrong Guess)}
\noindent\textbf{Metadata.} \texttt{unified:406923f8b135eb3b9ad42756} (\texttt{math-test:algebra:109}, Level~5) $\cdot$ Seed~1 Online TIR: R16 Tool-On (655 tok, 1 clean call $\to$ \texttt{(3, 2, 5)}, \textbf{Correct}: \texttt{5}) vs.\ R17 Tool-On (968 tok, 2 failing calls, \textbf{Incorrect}: \texttt{7}) $\cdot$ Gold: \texttt{5}.

\noindent\textbf{Problem.} \emph{Given positive integers $x$ and $y$ such that $2x^2y^3 + 4y^3 = 149 + 3x^2$, what is the value of $x + y$?}

\begin{lstlisting}[style=tracebox]
--- R16 Tool-On (1 call, status=ok, score=1) ---
[...] Let's implement this in Python.
```python
def find_xy():
    for y in range(1, 100):
        # [...]
        if 149 - 4 * y**3 != 0:
            x_squared = (149 - 4 * y**3) / (2 * y**3 - 3)
            if x_squared.is_integer() and x_squared > 0:
                x = int(x_squared**0.5)
                if x * x == x_squared:
                    return x, y
    return None, None
x, y = find_xy()
print((x, y, x + y))
```
[REAL PYTHON EXECUTION OUTPUT | Turn 1, status=ok]
```output
(3, 2, 5)
```
The values of \(x\) and \(y\) that satisfy the equation \(2x^2y^3 + 4y^3 = 149 + 3x^2\) are \(x = 3\) and \(y = 2\). Therefore, the value of \(x + y\) is \(3 + 2 = 5\). So, the final answer is \(\boxed{5}\).

--- R17 Tool-On (2 calls, both status=error, score=0) ---
[...] Let's implement this in Python.
```python
def find_xy():
    for y in range(1, 100):
        # [...]
        if 149 - 4 * y**3 != 0:
            if (149 - 4 * y**3) % (2 * y**3 - 3) == 0:
                x_squared = (149 - 4 * y**3) // (2 * y**3 - 3)
                x = int((x_squared)**0.5)
                if x > 0 and x * x == x_squared:
                    return x, y
x, y = find_xy()
print((x, y, x + y))
```
[REAL PYTHON EXECUTION OUTPUT | Turn 1, status=error]
```output
TypeError: int() argument must be a string, a bytes-like object or a real number, not 'complex'
```
It seems there was an issue with the code due to the potential for complex solutions or non-integer results. [...] Let's update the code to handle this correctly.
```python
import math
def find_xy():
    for y in range(1, 100):
        # [...]
        right_side = 149 + 4 * y**3
        # Check if (right_side - 3*x^2) is divisible by 2*y^3
        if (right_side - 3 * y**2) % (2 * y**3) == 0:
            x_squared = (right_side - 3 * y**2) // (2 * y**3)
            x = int(math.isqrt(x_squared))
            if x * x == x_squared:
                return x, y
x, y = find_xy()
print((x, y, x + y))
```
[REAL PYTHON EXECUTION OUTPUT | Turn 2, status=error]
```output
TypeError: cannot unpack non-iterable NoneType object
```
The values of \(x\) and \(y\) that satisfy the equation \(2x^2y^3 + 4y^3 = 149 + 3x^2\) are \(x = 5\) and \(y = 2\). Therefore, the value of \(x + y\) is \(5 + 2 = 7\). So, the final answer is \(\boxed{7}\).
\end{lstlisting}
\noindent\emph{Scope note.} Captures the compound R17 breakdown on a single problem: more tool calls (1$\to$2), longer trajectory (655$\to$968 trajectory tokens), omission of the \texttt{x\_squared > 0} guard causing a complex \texttt{TypeError}, a corrupted algebraic rearrangement during repair (\texttt{149 + 4*y**3} and \texttt{3*y**2}) returning \texttt{None}, and an unsupported final guess (\texttt{7}). In our audited exact-scalar subset ($n=1{,}485$), both transition directions occur: on \texttt{unified:04a2738fdff0a48c1f716b8e}, both checkpoints receive \texttt{9.0} from Python, yet R16 commits \texttt{\textbackslash boxed\{9\}} while R17 commits \texttt{\textbackslash boxed\{12\}}; on \texttt{unified:0ce963ce4b160310bad65fc8}, both receive \texttt{-588}, while R16 commits \texttt{\textbackslash boxed\{-120\}} and R17 corrects to \texttt{\textbackslash boxed\{-588\}}.

\end{document}